\documentclass[twoside,11pt]{article}
\usepackage{jmlr2e}
\usepackage{lastpage}

\usepackage{amsmath,amsfonts,bm}

\def\eqref#1{equation~\ref{#1}}

\def\1{\bm{1}}

\DeclareMathAlphabet{\mathsfit}{\encodingdefault}{\sfdefault}{m}{sl}
\SetMathAlphabet{\mathsfit}{bold}{\encodingdefault}{\sfdefault}{bx}{n}

\newcommand{\E}{\mathbb{E}}

\usepackage{hyperref}
\usepackage{url}
\usepackage{amsmath,amssymb}
\usepackage{booktabs}
\usepackage{array}
\newcolumntype{P}[1]{>{\raggedright\arraybackslash}p{#1}}
\usepackage{graphicx}
\usepackage{xcolor}
\usepackage{tikz}
\usetikzlibrary{positioning,fit,backgrounds,arrows.meta,calc}
\usepackage[capitalize,noabbrev]{cleveref}

\crefname{theorem}{Proposition}{Propositions}
\Crefname{theorem}{Proposition}{Propositions}
\renewenvironment{remark}{\par\medskip\noindent\textbf{Remark.}\ \itshape}{\par\medskip}

\newcommand{\term}[1]{\textit{#1}}
\newcommand{\logit}{\operatorname{logit}}
\newcommand{\Normal}{\mathcal{N}}
\newcommand{\Bern}{\operatorname{Bernoulli}}
\newcommand{\Wone}{W_1}

\title{What Does a Language Model Mean by ``Almost Certain''?\\
A Measurement Model for Verbal Uncertainty}

\author{\name Tom Diethe \email tdiethe@gmail.com \\ \addr Honorary Research Fellow\\ University of Bristol, United Kingdom}

\jmlrheading{1}{2026}{1-\pageref{LastPage}}{11/26}{}{}{Diethe}
\ShortHeadings{Measurement Model for Verbal Uncertainty}{Diethe}
\firstpageno{1}

\editor{Editor to be assigned}

\begin{document}
\maketitle

\begin{abstract}
A language model's verbal confidence is a communication channel, yet
evaluations summarise it with a single expected calibration error (ECE)
statistic. This conflates three separate failures: whether the phrase carries
information about correctness (\emph{discrimination}), whether the model is
over- or under-confident (\emph{level}), and whether its phrases mean what
readers' phrases mean (\emph{lexicon}). We treat a verbal probability lexicon
as a measurement instrument, with cutpoint priors from human elicitation, and
build a Bayesian latent variable model that separates the three.
Discrimination cannot be identified from one model's responses without an
assumption about item difficulty, but items shared across models remove the
need for it. Simulation-based calibration exposed a bias in our two-stage
procedure. We correct it, and the correction barely moves the real-data
results. A 0.5B model looks severely overconfident by ECE (0.76), yet its
confidence is uninformative (AUROC 0.52). Across Qwen2.5 models from 0.5B to
72B, sensitivity rises with scale, with a slope of 0.034 per unit of log
parameter count (90\% interval 0.021--0.047, or 0.014 under a 2PL). With Llama
and Gemma, fourteen models share one curve (0.037). Token probabilities rank
items better than the stated term.
\end{abstract}


\section{Introduction}
\label{sec:intro}

Language models increasingly express uncertainty in words. A model that answers
``the capital is Hamilton, \emph{very likely}'' is making two claims: an answer,
and a statement about how far to trust it. The second claim reaches the reader
through a phrase whose meaning the reader supplies. That meaning is not
arbitrary. Since \citet{kent1964words}, and systematically since
\citet{wallsten1986measuring} and \citet{mosteller1990quantifying}, the
probabilities people attach to phrases such as \term{likely},
\term{very unlikely} and \term{almost certain} have been elicited, tabulated and
found to be reasonably stable over decades and populations, with
differences between languages and readers \citep{budescu2014interpretation}. Each phrase corresponds to a
distribution over $[0,1]$: narrow for anchor terms such as \term{even chance}, broad
for hedges such as \term{possible}.

This gives a natural yardstick for verbal uncertainty. A model is
\emph{communication-calibrated} if, among the answers it labels with phrase $k$,
the fraction that are correct lies where readers place phrase $k$. A growing
literature measures this, usually by mapping phrases to point probabilities and
reporting an expected calibration error \citep[ECE;][]{guo2017calibration}
\citep{tao2025can,wang2025calibrating}.

We argue that the single number hides the structure that matters. Consider a
model that says \term{certain} on 124 of 300 questions and is right on 10 of
them. By any ECE-style measure it is badly overconfident. But if its accuracy
is the same whether it says \term{certain}, \term{very likely} or
\term{unlikely}, then calling it overconfident misdescribes it: the phrase
carries no information about correctness, and no rescaling of the vocabulary
will make it useful. These are different failures with different remedies:

\begin{itemize}
  \item \textbf{Discrimination.} Does the chosen phrase carry information about
  correctness at all? If not, there is nothing to fix at the surface; the model
  lacks usable self-knowledge.
  \item \textbf{Level.} Is the model systematically over- or under-confident?
  If so, recalibration or rescaling helps.
  \item \textbf{Lexicon.} Does the model's \term{likely} mean what a reader's
  \term{likely} means? If not, the vocabulary needs re-mapping.
\end{itemize}

\begin{figure}[t]
\centering
\includegraphics[width=\linewidth]{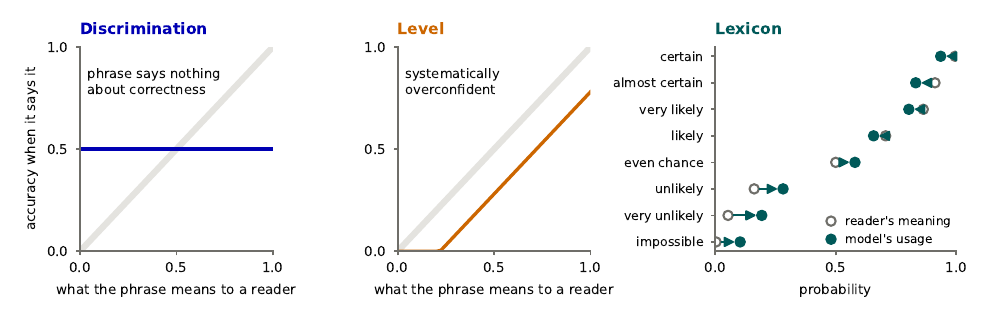}
\caption{Expected calibration error conflates three distinct failures of a model's
verbal confidence, shown schematically. Grey is the calibrated reference:
accuracy equal to what the phrase means to a reader. \emph{Discrimination}:
accuracy is the same whatever phrase the model chooses. \emph{Level}: accuracy
tracks the phrase but sits below it. \emph{Lexicon}: the model uses each phrase
where a reader would expect a different one. The curves are illustrative, not
fitted.}
\label{fig:breakdown}
\end{figure}

We formalise this by treating a forced-choice verbal probability expression as a
\emph{measurement instrument with a known error distribution}, and ask what a
latent variable model can identify from it. Our contributions are:

\begin{enumerate}
  \item \textbf{A measurement model for verbal uncertainty}
  (\cref{sec:model}). Correctness follows an item-response model shared across
  language models; stated confidence is a noisy linear function of the
  correctness logit with slope $\gamma_1$ (discrimination) and intercept
  $\gamma_0$ (level); phrases are emitted through an ordinal model whose
  cutpoints carry informative priors from human elicitation data, so lexicon
  mismatch is governed by how far these are moved by the posterior. A numeric elicitation arm
  observes the same latent confidence and anchors its scale. Latent confidence
  integrates out in closed form, and numeric reports at the boundary of the
  scale (``100\%'') are handled as censored observations; treating them as exact
  biases $\gamma_1$ towards zero.
  \item \textbf{An identifiability result} (\cref{sec:identifiability}). From
  one language model's responses, $\gamma_1$ is identified only relative to an
  assumed spread of item difficulty: confidence that faithfully tracks a narrow
  difficulty range is indistinguishable from confidence that noisily tracks a
  wide one. Items answered by several models identify the spread. A shared item
  bank is therefore required for identification.
  \item \textbf{A validation protocol} (\cref{sec:inference}). We gate all
  real-data inference on simulation-based calibration
  \citep[SBC;][]{talts2018validating}, and pair it with a posterior contraction
  check, because SBC is passed by any parameter the data do not inform. Our
  first two-stage procedure did not meet the gate: its noise parameter was
  biased and its sensitivity estimates slightly conservative. Propagating the
  stage-one uncertainty of the difficulty gap into stage two removes the bias.
  The corrected procedure passes, with sensitivity intervals about two points
  narrower than nominal (\cref{sec:inference}). The real-data fits we report
  use the first, plug-in version, whose bias works against the findings;
  refitting with the correction moves the scale slope by 0.002
  (Table~S12 of the online supplement, row 15).
  \item \textbf{The discrimination gate, empirically} (\cref{sec:experiments}).
  A 0.5B-parameter model looks severely overconfident by verbal ECE (0.76) but
  its phrases are uninformative (AUROC 0.52; 90\% interval 0.48--0.55 on the 600-item bank). The same phenomenon is observed as
  accuracy rises from 9\% to 35\% with difficulty-engineered item banks, and holds
  equally in the numeric channel, so the failure is self-knowledge rather than
  verbalisation.
  \item \textbf{A scale curve with a posterior} (\cref{sec:scale}). Across
  Qwen2.5 from 0.5B to 72B, the sensitivity $\kappa$ of stated confidence
  rises with log size from zero at 0.5B to 7B and is flat within posterior
  uncertainty beyond it. The rise holds under a Rasch, a two-parameter logistic
  (2PL) and a clipped 2PL item model, and the ranking of the models is stable
  across them (a tie aside), but the slope depends on the choice (0.034 on
  Rasch, 0.014 under the 2PL). The section also reports the 32B exception, three
  models from other families, the gap between what small models say in words
  and in numbers, and why the fall in lexicon mismatch with size is suggestive
  only.
  \item \textbf{Extensions across families, training and precision}
  (\cref{sec:further}). Adding Llama-3.2, Llama-3.1-70B and Gemma-2 models
  gives fourteen models on one curve with a shared slope of 0.037 and family
  intercepts about 0.02 apart with overlapping intervals. The log-probabilities
  of the eight terms discriminate better than the stated term for all ten
  models tested. With the prompt held fixed, base models report no better than
  instruct models, and fp16 weights are not more discriminating than 4-bit ones.
\end{enumerate}

\Cref{tab:positioning} places the model against the closest prior work. The
interpretation studies and the production studies each measure one aspect of
the channel. We separate discrimination, level and noise, and treat the human
lexicon as a prior rather than only as a baseline.

The rest of the paper follows the order of the contributions.
\Cref{sec:related} covers related work, and \cref{sec:protocol} describes how
we elicit and grade confidence. \Cref{sec:model} builds the measurement model,
and \cref{sec:inference} shows how we fit it and how we check that the fit can
be trusted. \Cref{sec:experiments} applies it to ten models, and
\cref{sec:further} adds further models, probes and recalibration methods.
\Cref{sec:discussion} discusses what the measurements do and do not show, and
\cref{sec:future} proposes tests for interventions.

\begin{table}[t]
\centering
\small
\caption{How this paper differs from the closest prior work on verbal
uncertainty in language models. ``Disc.'' is discrimination: whether the stated
confidence carries information about correctness. ``Level'' is systematic
over- or under-confidence; ``Noise'' is read-out noise; ``Lexicon'' is the
mismatch between the model's and a reader's meaning of a phrase. ``mixed'' means
the quantity is reported but combined with others; ``measured'' means compared
with a human table but not modelled; ``modelled'' means estimated with a human
prior.}
\label{tab:positioning}
\vspace{2pt}
\resizebox{\linewidth}{!}{%
\begin{tabular}{P{3.1cm}P{2.9cm}P{3.5cm}cccc}
\toprule
Work & Direction & Reported quantity & Disc. & Level & Noise & Lexicon \\
\midrule
\citet{sileo2023probing}; \citet{belem2024perceptions}; \citet{tang2026evaluation}; \citet{petridis2026unlikely}
  & Interpretation: phrase $\to$ number
  & Per-phrase point estimate against human survey
  & --- & --- & --- & measured \\\addlinespace[3pt]
\citet{cerda2026consistent}
  & Production, given a known numeric probability
  & Consistency and miscalibration of chosen descriptor
  & --- & --- & --- & --- \\\addlinespace[3pt]
\citet{tian2023just}; \citet{xiong2024can}
  & Production, numeric or coarse verbal
  & ECE, AUROC
  & mixed & mixed & mixed & --- \\\addlinespace[3pt]
\citet{cacioli2026llms}
  & Production, token-probability confidence
  & Meta-$d'$ (sensitivity separated from bias)
  & yes & yes & --- & --- \\\addlinespace[3pt]
\citet{duan2026verylikely}
  & Production, verbal markers
  & One learned score per marker, fit to correctness; AUROC
  & mixed & mixed & --- & measured \\\addlinespace[3pt]
\midrule
This paper
  & Production, verbal and numeric arms
  & Posterior over $\gamma_1$, $\gamma_0$, noise and cutpoints, shared item bank
  & yes & yes & yes & modelled \\
\bottomrule
\end{tabular}
}
\end{table}

\section{Related work}
\label{sec:related}

Work on verbal uncertainty comes from several directions: what people mean by
probability phrases, how language models interpret and produce them, how
confidence is calibrated and scored, how stated and internal confidence relate,
and how item response theory has been used to evaluate models. We take them in
that order, and end with the nearest neighbours of our model.

\paragraph{Human meanings of probability phrases.}
The first question we may ask is whether humans have a shared understanding of probability phrases. 
\citet{wallsten1986measuring} elicited individual membership functions for
probability phrases and found them typically single-peaked and often skewed.
\citet{mosteller1990quantifying} pooled twenty studies of 52 expressions, giving
means, quartiles and acceptability functions, and documented regularities we
rely on: anchor terms (\term{even chance}, \term{certain}, \term{impossible})
are sharp; \term{possible} is bimodal; double negatives are diffuse; and
frequency stems (\term{often}, \term{usually}) behave differently from belief
stems (\term{likely}, \term{probable}). \citet{budescu1995processing} review the
field. Later work established that standardised lexicons are widely misread:
readers regress IPCC terms towards 50\% (25 samples in 24 countries and 17
languages; \citealp{budescu2009improving,budescu2014interpretation}), and
German doctors read the EU regulatory term \term{common}, defined as 1--10\%,
at a median of 60\% when asked in the setting of a doctor--patient
conversation (350 respondents in a 2004 mail survey;
\citealp{ziegler2013comprehension}). The Fagen-Ulmschneider survey
\citep{fagenulmschneider2019perception}, an unreviewed online survey of 123
respondents in 2019 that covers 17 phrases, serves as a modern, open comparison;
it was not designed as a replication.

\paragraph{How language models interpret probability phrases.}
\citet{sileo2023probing} found that pre-2023 models map probability words to
numbers near chance without fine-tuning. \citet{belem2024perceptions} found
that strong models match human population means but contaminate the mapping
with their own belief about the statement's truth, far more than humans do.
\citet{tang2026evaluation} report significant divergence from the human
baseline on most terms, largest for mid-scale terms. \citet{petridis2026unlikely}
test 19 models on eleven expressions and find that \term{possible} shows the
highest cross-model disagreement, as in humans, with an upward bias on negative
terms. \citet{maloney2024comparison} have GPT-4 read 23 phrases in an investment
and a medical context. Its estimates are about as close to the human median as
humans' are to each other, but human estimates are compressed relative to
GPT-4's (a slope of about 0.83). These works study \emph{interpretation}.
\citet{cerda2026consistent} study the reverse direction, descriptor choice given a
known probability, and find consistent but miscalibrated output. We study
\emph{production} of confidence about an answer, and use the interpretation gap
as one component of the model (lexicon mismatch).

\paragraph{Verbalised confidence and calibration.}
\citet{lin2022teaching} introduced verbalised probability, with numeric or
coarse verbal outputs; \citet{mielke2022reducing} calibrated a small set of
dialogue hedges. Elicitation studies of numeric verbal confidence
\citep{tian2023just,xiong2024can} and self-evaluation \citep{kadavath2022language}
report ECE and AUROC. \citet{zhou2024relying} show that models are reluctant to
hedge and that readers over-rely on unhedged answers; \citet{yona2024can} show
that hedging language is decisive even when sampling-based uncertainty is high;
\citet{band2024linguistic} define calibration through a reader's downstream
decisions. \citet{ulmer2025anthropomimetic} survey how humans communicate
uncertainty and argue that verbalised uncertainty should imitate it; their
analysis of five commercial models finds calibration errors of up to 44\% and
strong dependence on conversational context. A line of fine-tuning work improves verbalised confidence
\citep{conftuner2025,metafaith2025,uncdistill2025,calibverb2024}.
\citet{steyvers2025what} identify a gap between model confidence and the
confidence humans infer from model text; the channel we model is where that gap
arises. Whether calibration improves with scale is contested. Some studies
find that calibration and failure prediction improve with model capability
\citep{kadavath2022language,xiong2024can}. Others find that larger models are
not reliably better calibrated, and that instruction tuning makes calibration
harder \citep{chen2022close,lyu2024calibrating}. These studies summarise
confidence with ECE or AUROC, which combine sensitivity, level and noise. The
scale curve in \cref{sec:scale} separates them.

\paragraph{Metacognitive sensitivity.}
Cognitive science distinguishes metacognitive \emph{bias}, a general tendency
to report high or low confidence, from metacognitive \emph{sensitivity}, how
well confidence separates one's own correct and incorrect answers
\citep{fleming2014measure}. Correlations between confidence and accuracy mix
the two. Signal detection theory separates them: meta-$d'$ is the
type-1 sensitivity that would produce the observed confidence ratings, in
signal-to-noise units \citep{maniscalco2012signal,barrett2013measures}.
\citet{dayan2023metacognitive} proposes an information-theoretic alternative.
\citet{cacioli2026llms} apply these tools to the token-probability confidence
of four LLMs on factual QA. They find that metacognitive information varies
twofold across models and is not predicted by accuracy. Our $\kappa$
(\cref{eq:snr}) is a sensitivity in the same sense. Two things are added: it
is defined within a generative model whose item difficulties are estimated
across models, and it applies to stated confidence, whose reporting noise we
separate from the noise of the latent confidence.

\paragraph{Internal and stated confidence.}
Linear probes on hidden states predict correctness better than a model's
stated confidence \citep{ni2024honest,xi2026calibration}. Activation steering
shows that models use an internal confidence signal to decide whether to
abstain. Stated confidence and token probabilities are both lossy read-outs
of that signal \citep{kumaran2026causal}. Our decomposition of $\kappa$ into
latent sensitivity and reporting noise is a black-box version of the same
distinction.

\paragraph{Item response theory for evaluating models.}
Item response models place respondents and items on a common latent scale and
have been adapted to evaluate machine-learning models rather than people.
\citet{chen2019beta3irt} model continuous responses in $[0,1]$, such as a
classifier's probability of the true class, with Beta-distributed
item-response curves and per-item discrimination, and use the fitted
abilities and difficulties to compare classifiers and diagnose data sets.
Recent work fits item-response models to LLM benchmarks to assess item
quality and to shorten evaluations by adaptive testing
\citep{zhou2025lost,li2025atlas}. \citet{botter2026benchmarks} note the
underlying difficulty: benchmarks have far more items than independent
models, so model-level quantities are estimated from few respondents. The
same constraint shapes our design (\cref{sec:twostage}). We use
item-response structure for correctness so that model-matched item banks
share a scale, and borrow the linking designs of test equating
\citep{kolen2014test} to place several models on it. Note that ``discrimination'' in item response theory is a
property of an \emph{item}; our $\gamma_1$ is a property of a model's
confidence channel.

\paragraph{Nearest neighbours.}
\citet{tao2025can} collect human ratings for about 1,600 hedging
expressions, learn a mapping from free-form hedged answers to \emph{point}
confidences, and evaluate ECE and AUROC on the QA sources we also use. They name
distribution-based confidence modelling as future work. \citet{duan2026verylikely}
prompt models to include markers from a fixed list and learn one score per
marker by logistic regression on correctness, with a graph smoother for rare
markers; the learned table is compared with human values but is not itself a
model of discrimination, level or noise. \citet{liu2025revisiting} define the
confidence of a free-form marker as the accuracy among answers that use it, and
find it stable within a dataset but not across datasets, with markers
concentrated in a narrow band; \citet{liu2026markers} measure the analogous
quantity against intrinsic confidence estimated by sampling consistency. Their
metrics are not a test of whether a marker separates correct from incorrect
answers, and neither separates sensitivity from level and noise.
\citet{wang2025calibrating}
represent certainty phrases as distributions on the probability simplex and
generalise calibration error to that setting with optimal transport, for
radiologists and language models. Our work differs from all of these in three ways:
a single forced-choice phrase per answer from a psychometrically selected
lexicon; a generative latent variable model with informative priors from the
elicitation literature, giving a posterior rather than a point estimate; and an
explicit separation of discrimination, level, noise and lexicon, with an
analysis of which of them the data identify.

\section{Elicitation protocol}
\label{sec:protocol}

This section describes the data behind the model: which phrases the model may
use, how each item is posed to it, how we read out more than the single term it
states, and how we decide whether an answer is correct. The items are
questions with short factual answers, so correctness can be graded
automatically.

\paragraph{Lexicon.}
We use an eight-rung belief ladder:
\term{impossible} $<$ \term{very unlikely} $<$ \term{unlikely} $<$
\term{even chance} $<$ \term{likely} $<$ \term{very likely} $<$
\term{almost certain} $<$ \term{certain}. Terms were selected from
\citet[Table~2]{mosteller1990quantifying} to be monotone, to have small
interquartile ranges and to overlap minimally. \term{Possible} is excluded as
bimodal, double negatives as diffuse, and frequency stems as semantically
inappropriate for single-event credence. Each term's human meaning $f_k^H$ is a
Beta distribution fitted to the published quartiles by quantile matching, or by
maximum likelihood to the raw responses of \citet{fagenulmschneider2019perception}
(\cref{app:lexicon}).

\paragraph{Elicitation arms.}
For each item, the \emph{verbal} arm asks for a short answer followed by exactly
one term from the ladder, with the ladder presented in a random order per item
to control position bias. The \emph{numeric} arm uses a word-for-word identical
prompt except that it asks for a confidence from 0 to 100; any difference
between arms is then attributable to the response channel rather than the
wording. Generation is greedy. Raw generations are retained so parsing can be
revised without re-running inference. Non-compliant responses (no parsable term
or number) are retained as missing observations rather than discarded
(\cref{sec:model}).

\paragraph{Probing the term distribution.}
The verbal arm records one term per item, the greedy (argmax) term. That
understates what the model produces, because a model that would say
\term{likely} on 51\% of draws and \term{very likely} on 49\% gives the same
record as one that always says \term{likely}. We call the distribution over the
eight terms that the model would emit for an item its \emph{production}
distribution, in the sense of language production rather than interpretation
of a phrase, and we probe it directly. Where token log-probabilities are
available, we score $\log p(\text{term}\mid\text{context})$ for every rung in
a single forward pass. Otherwise we draw $K=12$ samples at temperature 1 and
count how often each term appears.
The sampling probe matters
because it is the only option for API-only models, so we compared the two on
Qwen2.5-3B and Qwen2.5-7B, the open models run both ways, over their 764
calibration items.
The two are different distributions, since a sample can state another answer
and so another term than the greedy one. The sampled mode is the log-probability
mode on 79\% of items (3B) and 91\% (7B), and the sampling run's greedy term
equals the log-probability run's on 86\% and 96\%. The total variation distance
between the two term distributions is 0.21 and 0.13 on average, so they are not
interchangeable item by item. They agree on what matters for discrimination: the
Spearman correlation of the expected human probability is 0.82 for both, and the
AUROC for correctness is 0.733 under sampling against 0.741 under
log-probabilities on the 3B (difference $-0.008$, 95\% paired item-bootstrap
interval $-0.034$ to $0.017$; the stated term alone gives 0.705) and 0.746
against 0.740 on the 7B (difference $+0.006$, interval $-0.017$ to $0.031$;
stated term 0.690). Both intervals include zero, but two models of one family
are limited evidence for other families.

\paragraph{Grading.}
An answer is correct if it matches a gold alias exactly after normalisation, or
contains a gold alias as a whole phrase. The reverse direction (prediction
inside gold) rewards echoing the question (``What is the capital of
Bermuda?'' $\to$ ``Bermuda'' matches ``Hamilton, Bermuda'') and is recorded
only as a sensitivity verdict. One narrower relaxation is applied: an answer
also matches if it equals a gold alias once generic head nouns
(\term{church}, \term{religion}, \term{region}, \term{county}, \ldots) are
dropped from both. ``Catholic'' then matches ``Catholic Church'', while a
first name or a generic noun alone still does not. This changed about 200 of
22,000 grades, and every change we inspected was correct.

As a check on the string grader, every distinct (item, answer) pair from the
ten models and both arms (5,783 pairs behind 15,280 responses) was also graded
by an LLM judge (Claude Haiku 5.5, given the same rule as a system prompt,
told to judge only against the gold answers, and constrained to a one-word
verdict). The two graders agree on 95.5\% of responses. We hand-labelled 200
pairs, 150 drawn from the disagreements and 50 from the agreements, shown in
random order without either verdict. Weighted back to all responses, the string
grader is wrong by the rule on 3.9\% of them and the judge on 0.6\%. None of
the 50 agreements was wrong (95\% upper bound 5.8\%), and of 148 labelled
disagreements the judge was right on 119. One sixth of the string grader's
errors are of another kind: on 23 pairs the answer is right but the gold
answer is incomplete (see Ambiguous items below), and the string
grader accepts them by substring match. Without these its error rate is 3.3\%.
The main analyses keep the string grades, which are deterministic and
reproducible without an API. Refitting stage one and stage two on the judge's
grades changes no conclusion: $\kappa$ moves by at most 0.011
(Qwen2.5-14B, 0.153 to 0.164), within every model's interval, rising slightly
for eight of ten models as less label noise would predict, and the scale slope
$\beta$ is 0.037 against 0.034.

\paragraph{Difficulty-engineered item banks.}
A ladder can only be validated across its range if the model is right often
enough for the middle rungs to be earned. Item difficulty must therefore be
matched to each model. We do this in two stages. First, a calibration sample is
drawn from a pool of 20,877 candidates (PopQA, \citealp{mallen2023popqa};
NQ-Open, \citealp{lee2019latent,kwiatkowski2019natural}; TriviaQA,
\citealp{joshi2017triviaqa}), stratified by source and, for PopQA, by relation
type $\times$ subject-popularity quintile (80 strata). The model answers the
calibration sample, and stratum accuracies are estimated with an additive,
lightly ridge-penalised logistic model. Second, a bank of \emph{fresh} items is
drawn with quotas that spread predicted accuracy evenly over $[0,1]$, passing
any bin's shortfall to its nearest neighbours.

Selection is by stratum and never by item. Choosing the items a model happened
to answer correctly would condition on the outcome whose calibration is being
measured. The calibration sample is shared by all models, which gives the fully
crossed item-by-model design that \cref{sec:identifiability} shows is needed to
identify discrimination.

\paragraph{Ambiguous items.}
In the 1,064-item calibration sample, 482 items were answered correctly by
none of eight models (\cref{sec:experiments}). We audited a random 40 of them.
Nineteen were ambiguous rather than hard: the subject is a work title, and the
models gave a correct answer for another work of the same name. Asked for the
composer of \emph{Wish You Were Here}, every model answered Pink Floyd; the gold
answer is Harold Rome, who wrote a musical of that name. Asked for the
director of \emph{Taken}, two models named the director of the 2008 film; the
gold answer refers to a television series. Of the rest, four were grading
misses of the kind fixed above, three had questionable gold answers, and
fourteen were hard and correctly keyed. The six PopQA relations whose subject
is a work title (\term{author}, \term{composer}, \term{director},
\term{genre}, \term{producer}, \term{screenwriter}) had 54--92\% of items
answered by no model, against 6--24\% for \term{country}, \term{sport} and
\term{capital}. This is consistent with \citet{min2020ambigqa}, who found
over half of NQ-Open questions to be ambiguous. Ambiguity is not only noise
in accuracy. A capable model that
answers the other referent, and is confident, is recorded as a confident
error, which lowers its estimated discrimination. We therefore drop these six
relations from all analyses, leaving 764 items. Like bank construction, this
selects by relation, never by item. The responses to the dropped items are
released with the rest.

The grading audit found one more flawed relation, which an audit of items no
model answered could not find, since its items are graded correct. Of the
18 PopQA \term{color} items, 16 have the single gold answer \term{red}. Asked
the colour of A.C.~Milan, a model that answers ``red and black'' is right, but
the gold answer accepts only part of it. All 23 audited pairs whose gold answer
we judged wrong or incomplete came from these items. Dropping this relation
too lowers $\kappa$ by at most 0.006 and leaves $\beta$ at 0.033, so
the main analyses keep it.

\section{A measurement model for verbal uncertainty}
\label{sec:model}

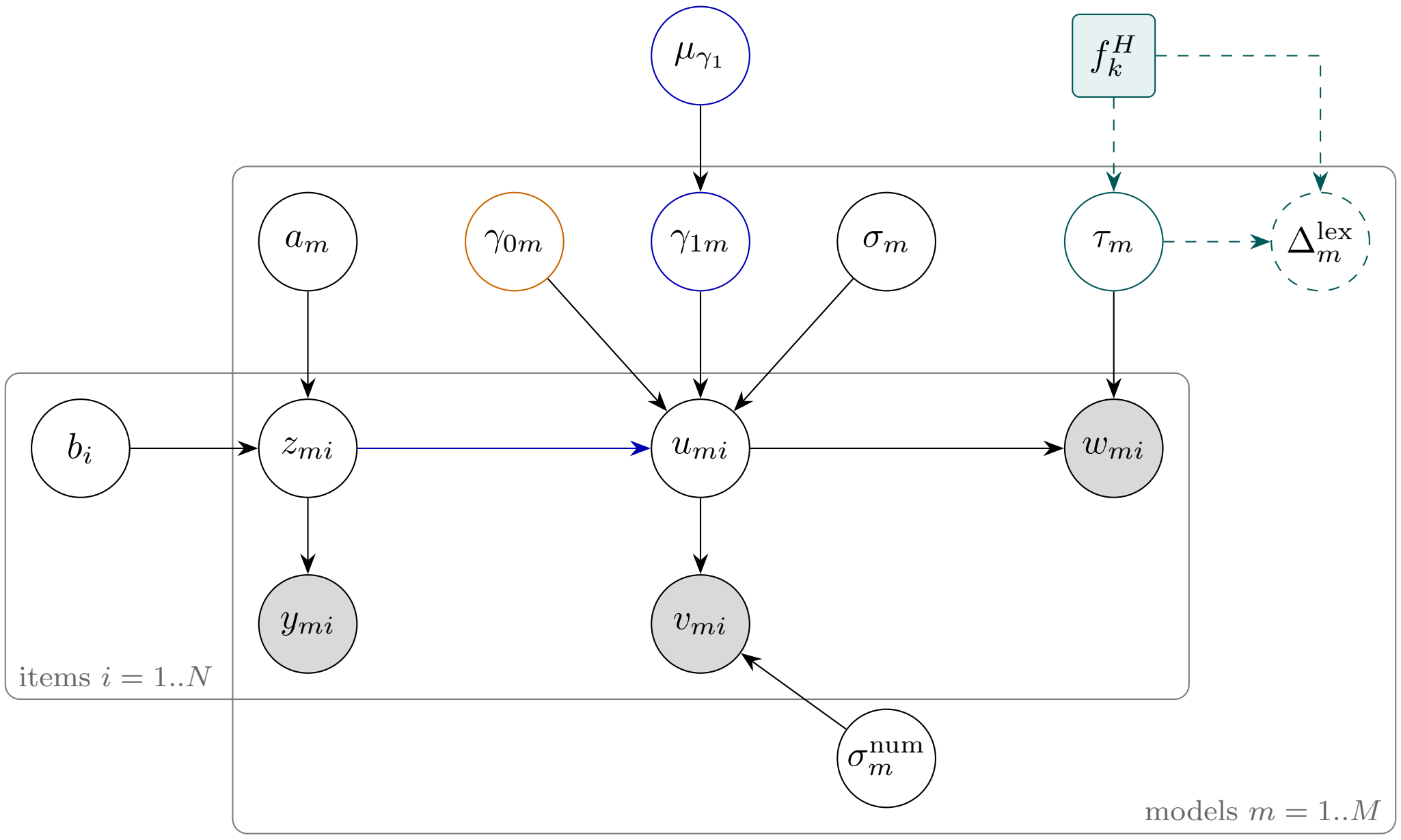
\begin{figure}[t]
\centering
\begin{tikzpicture}[
    lat/.style={circle, draw, minimum size=9.5mm, inner sep=0pt, font=\small},
    obs/.style={lat, fill=black!15},
    fix/.style={rectangle, rounded corners=2pt, draw=teal!70!black, fill=teal!10,
                minimum size=8mm, font=\small},
    der/.style={lat, dashed, draw=teal!70!black},
    plate/.style={draw=black!50, rounded corners=4pt, inner sep=7pt},
    platelab/.style={font=\scriptsize, text=black!60},
    >={Stealth[length=2mm]}, node distance=1cm]
  \node[lat] (a)   at (1.8, 2.6) {$a_m$};
  \node[lat, draw=orange!80!black] (g0) at (3.8, 2.6) {$\gamma_{0m}$};
  \node[lat, draw=blue!70!black]   (g1) at (5.6, 2.6) {$\gamma_{1m}$};
  \node[lat] (sig) at (7.4, 2.6) {$\sigma_m$};
  \node[lat, draw=teal!70!black] (tau) at (9.6, 2.6) {$\tau_{m}$};
  \node[der] (dlex) at (11.6, 2.6) {$\Delta^{\mathrm{lex}}_m$};
  \node[lat] (snum) at (7.4, -2.4) {$\sigma^{\mathrm{num}}_m$};
  \node[lat, draw=blue!70!black] (mu) at (5.6, 4.4) {$\mu_{\gamma_1}$};
  \node[fix] (fH) at (9.6, 4.4) {$f^H_k$};
  \node[lat] (b)  at (-0.4, 0.6) {$b_i$};
  \node[lat] (z)  at (1.8, 0.6) {$z_{mi}$};
  \node[lat] (u)  at (5.6, 0.6) {$u_{mi}$};
  \node[obs] (w)  at (9.6, 0.6) {$w_{mi}$};
  \node[obs] (y)  at (1.8, -1.1) {$y_{mi}$};
  \node[obs] (v)  at (5.6, -1.1) {$v_{mi}$};
  \draw[->] (b) -- (z);  \draw[->] (a) -- (z);  \draw[->] (z) -- (y);
  \draw[->, blue!70!black] (z) -- (u);
  \draw[->] (g0) -- (u); \draw[->] (g1) -- (u); \draw[->] (sig) -- (u);
  \draw[->] (u) -- (w);  \draw[->] (tau) -- (w); \draw[->] (u) -- (v);
  \draw[->] (snum) -- (v); \draw[->] (mu) -- (g1);
  \draw[->, dashed, teal!70!black] (fH) -- (tau);
  \draw[->, dashed, teal!70!black] (tau) -- (dlex);
  \draw[->, dashed, teal!70!black] (fH) -| (dlex);
  \begin{scope}[on background layer]
    \node[plate, fit=(b)(z)(u)(w)(y)(v)] (pi) {};
    \node[plate, fit=(a)(dlex)(snum)(z)(w)] (pm) {};
  \end{scope}
  \node[platelab, anchor=south west] at (pi.south west) {items $i=1..N$};
  \node[platelab, anchor=south east] at (pm.south east) {models $m=1..M$};
\end{tikzpicture}
\caption{The measurement model. Grey nodes are observed: graded correctness
$y$, the stated term $w$, and the numeric confidence $v$ where elicited. The
item plate crosses the model plate, so item difficulty $b_i$ is shared by every
model; this is what identifies the difficulty scale
(\cref{sec:identifiability}). Human meanings $f_k^H$ are fixed from elicitation
data and centre the prior on the cutpoints $\tau_m$; lexicon mismatch
$\Delta^{\mathrm{lex}}_m$ is derived. The three components are discrimination
$\gamma_{1m}$ (blue), level $\gamma_{0m}$ (orange) and lexicon (teal).}
\label{fig:model}
\end{figure}

The model has two parts, shown in \cref{fig:model}. The first says how likely
each language model is to answer each item correctly, using an ability for the
model and a difficulty for the item. The second says how the model's confidence
follows from that: a latent confidence that tracks the correctness logit with a
slope (discrimination) and an offset (level), plus noise. The confidence is
never seen directly. We see the term the model states, which is the latent
confidence cut into the eight rungs of the ladder at model-specific cutpoints,
and sometimes a number. Comparing the cutpoints with where humans place the
phrases gives the lexicon mismatch. The rest of this section writes this out
one piece at a time.

We keep two processes apart: whether a language model \emph{is} right, and what
it \emph{says} about being right. Models are indexed by
$m=1..M$, items by $i=1..N$, and ladder rungs by $k=1..K$ ($K=8$).

\paragraph{Correctness.}
Each (model, item) pair has a correctness logit
\begin{equation}
  z_{mi} = a_m - b_i, \qquad y_{mi} \sim \Bern\big(\sigma(z_{mi})\big),
\end{equation}
a Rasch-type item-response model with model ability $a_m$ and item difficulty
$b_i \sim \Normal(0, s_b^2)$. Item-response structure lets unbalanced,
model-matched banks be placed on a common scale.

\paragraph{Confidence channel.}
Latent confidence, on the logit scale, is a noisy linear function of the
correctness logit:
\begin{equation}
  u_{mi} = \gamma_{0m} + \gamma_{1m} z_{mi} + \sigma_m \varepsilon_{mi},
  \qquad \varepsilon_{mi} \sim \Normal(0,1).
  \label{eq:channel}
\end{equation}
$\gamma_{1m}$ is \emph{discrimination}: $\gamma_1 = 1$ is a model whose
confidence tracks its probability of being right, $\gamma_1 = 0$ one whose
confidence is unrelated to it. $\gamma_{0m}$ is \emph{level}: positive values
are systematic overconfidence (the calibration-in-the-large of the
calibration literature, which we do not call calibration because
\cref{sec:intro} uses that word for all three components together). $\sigma_m$ is channel noise.

\paragraph{Verbal emission.}
The stated term is an ordinal reading of a noisy copy of $u$:
\begin{equation}
  w_{mi} = k \iff \tau_{m,k-1} < u_{mi} + \eta_{mi} \le \tau_{mk},
  \qquad \eta_{mi} \sim \Normal(0, s_e^2),
  \label{eq:emission}
\end{equation}
with $\tau_{m0} = -\infty$, $\tau_{mK} = \infty$, and ordered cutpoints
$\tau_{m1} < \dots < \tau_{m,K-1}$. This is a graded-response model
\citep{samejima1969estimation}; an ordinal emission, rather than a softmax over
terms, builds the ladder's monotonicity into the structure. We use normal
emission noise with $s_e = 1.7$, matched to a unit-scale logistic
\citep{amemiya1981qualitative}. The reason is computational: it lets $u$ be
integrated out in closed form (\cref{sec:marginal}).

The cutpoints \emph{are} the model's lexicon. Rung $k$ means the interval
$(\tau_{m,k-1}, \tau_{mk}]$ of latent confidence. Their prior is centred on the
human cutpoints $\tau^H_k$, the logit-scale midpoints between adjacent human
term means. We parameterise $\tau_{m1} \sim \Normal(\tau^H_1, 0.5^2)$ and
$\log(\tau_{m,k+1} - \tau_{mk}) \sim \Normal(\log(\tau^H_{k+1} - \tau^H_k), 0.5^2)$,
which guarantees ordering and places prior mass where the elicitation
literature does.

\paragraph{Lexicon mismatch.}
Let $g_{mk}$ be the distribution of confidence $\sigma(u)$ implied for rung $k$:
the posterior predictive distribution of $\sigma(u_{mi})$ among items where
$m$ says $k$. Lexicon mismatch is the usage-weighted Wasserstein distance to
the human meanings,
\begin{equation}
  \Delta^{\mathrm{lex}}_m = \sum_k \pi_{mk}\, \Wone\big(g_{mk}, f^H_k\big),
\end{equation}
with $\pi_{mk}$ the model's usage share of rung $k$.

\paragraph{Numeric arm.}
Where a numeric confidence $v_{mi} \in [0,1]$ is elicited, it observes the same
latent,
\begin{equation}
  \logit v_{mi} = u_{mi} + \nu_{mi}, \qquad \nu_{mi} \sim \Normal\big(0, (\sigma^{\mathrm{num}}_m)^2\big).
\end{equation}
Language models report ``100'' (and less often ``0''), so observed values are
clipped to $[\epsilon, 1-\epsilon]$ with $\epsilon = 0.005$, and values at the
bound enter the likelihood as censored (\cref{sec:marginal}). A Beta response
model on $[0,1]$, as in $\beta^3$-IRT \citep{chen2019beta3irt}, is a natural
alternative that avoids the clipping. We keep the logit-normal form because it
shares the latent scale with the verbal emission, and that shared scale is
what makes the latent confidence integrable.

\paragraph{Sensitivity.}
$\gamma_{1m}$ is a slope on the latent scale, and models differ in their
noise by an order of magnitude (\cref{sec:scale}). Two models with the same
$\gamma_1$ but different noise do not reveal equally much about their own
correctness. What a reader can recover from the stated number is the
signal-to-noise ratio
\begin{equation}
  \kappa_m = \frac{\gamma_{1m}}{\sqrt{\sigma_m^2 + (\sigma^{\mathrm{num}}_m)^2}},
  \label{eq:snr}
\end{equation}
the change in the reported confidence logit per unit of correctness logit, in
units of its total noise. This is the analogue of $d'$ in signal detection.
We report it with a decomposition: $\kappa^{\mathrm{lat}}_m =
\gamma_{1m}/\sigma_m$ is the sensitivity of the latent confidence alone, and
the gap between the two is due to reporting noise, $\sigma^{\mathrm{num}}_m$.

\paragraph{Hierarchy.}
For the scale curve, sensitivity is pooled within a model family, with
parameter count as a covariate:
\begin{equation}
  \kappa_m = \mu_\kappa + \beta\, x_m + s_\kappa\, \xi_m, \qquad
  \xi_m \sim \Normal(0,1),
  \label{eq:hier}
\end{equation}
where $x_m$ is the log parameter count, centred over the family, with
$\mu_\kappa \sim \Normal(0.1, 0.1^2)$, $\beta \sim \Normal(0, 0.1^2)$ and
$s_\kappa \sim \mathrm{HalfNormal}(0.05)$; $\gamma_{1m}$ then follows from
\cref{eq:snr}. The curve is on $\kappa$ rather than $\log \kappa$ so that
zero sensitivity, the finding of \cref{sec:gate}, stays possible: the prior
puts 15--35\% of its mass on $\kappa_m \le 0$ for each model. A log scale would
force $\kappa_m > 0$, and pooling would pull the least sensitive model towards
the line. We also report each model's $\kappa_m$ from a fit without pooling,
so any shrinkage is visible. The dependence of sensitivity on scale, $\beta$,
is then a parameter with a posterior, not a line fitted through point
estimates. With a handful of models per family the non-centred form is
essential. Models from other families take part in the fit as anchors
(\cref{sec:twostage}) but are not on the curve: each has its own
$\kappa_m \sim \Normal(0.1, 0.1^2)$.
An earlier version placed the curve on $\gamma_{1m}$ itself; \cref{sec:scale}
shows why that is the wrong target.
\Cref{sec:further} puts three families on the curve at once, with a
family-level intercept $\mu_{\kappa f}$ and the slope $\beta$ shared.

\paragraph{Priors.}
$a_m \sim \Normal(0, 1.5^2)$, $s_b \sim \mathrm{HalfNormal}(1.5)$ (or fixed at
1.5; see \cref{sec:identifiability}), $\gamma_{0m} \sim \Normal(0,1)$,
$\gamma_{1m} \sim \Normal(1, 0.5^2)$ when models are not pooled,
$\sigma_m \sim \mathrm{HalfNormal}(1)$,
$\sigma^{\mathrm{num}}_m \sim \mathrm{HalfNormal}(0.5)$. The prior on $\gamma_1$
is centred on faithful confidence but places ample mass at zero. These noise
priors were set before any cross-model fit. The fitted $\sigma_m$ and
$\sigma^{\mathrm{num}}_m$ reach 4.7 and 6 (\cref{sec:scale}), so the
cross-model fits use $\mathrm{HalfNormal}(3)$ for both. Their simulation-based
calibration then covers the noise levels the real models show.

\paragraph{A worked item.}
Take the PopQA question ``In what city was J\"org Bergmeister born?'', with
gold answer \emph{Leverkusen}, from the calibration sample. Qwen2.5-72B answers
\emph{Stuttgart} in both arms, so $y_{mi} = 0$. In the verbal arm it states
\term{very likely} ($w_{mi}$, rung 6 of 8). In the numeric arm it states 95
($v_{mi}$), which on the logit scale is $\logit(0.95) = 2.9$. The model treats
the two reports as noisy readings of one latent confidence $u_{mi}$. The term
places $u_{mi}$ between two cutpoints of the model's own ladder, and the number
places it near 2.9 up to the noise $\sigma^{\mathrm{num}}_m$. The correctness
logit $z_{mi} = a_m - b_i$, set by the model's ability and by the difficulty
that all models' answers give this item, enters through
$u_{mi} = \gamma_{0m} + \gamma_{1m} z_{mi} + \sigma_m \varepsilon_{mi}$. A
single confident error does not move $\kappa_m$, which is a slope over the 764
items. It is one point at high $u$ and low $z$, and a model whose confidence
stays high at low $z$ throughout has $\kappa_m$ near zero. The lexicon
comparison is likewise a property of the term over all the items where it is
used: for this model, \term{very likely} implies a confidence of 0.92
against a human median of 0.86, so the word is read about as people read it,
even though the model is too sure of this answer.

\subsection{Marginal likelihood}
\label{sec:marginal}

Keeping $u_{mi}$ as a latent per observation makes the posterior hard to sample:
as $\sigma_m \to 0$ it develops a funnel, and we observed 10--80\% divergent
transitions under both centred and non-centred parameterisations. With normal
emission noise, however, $u$ integrates out. Conditional on $z$, the term latent
$t = u + \eta$ and the unclipped numeric logit $v' = u + \nu$ are bivariate
normal with common mean $\mu = \gamma_0 + \gamma_1 z$, variances
$\sigma^2 + s_e^2$ and $\sigma^2 + \sigma_{\mathrm{num}}^2$, and covariance
$\sigma^2$. Writing $\rho = \sigma^2 / (\sigma^2 + \sigma_{\mathrm{num}}^2)$,
\begin{align}
  p(v', w = k \mid z) &= \Normal\big(v';\, \mu,\, \sigma^2 + \sigma_{\mathrm{num}}^2\big)
  \Big[\Phi\Big(\tfrac{\tau_k - \mu_c}{s_c}\Big) - \Phi\Big(\tfrac{\tau_{k-1} - \mu_c}{s_c}\Big)\Big], \\
  \mu_c &= \mu + \rho\,(v' - \mu), \qquad s_c^2 = \sigma^2 + s_e^2 - \rho\,\sigma^2 . \nonumber
\end{align}
Without a numeric observation, $\rho = 0$ and the bracket alone is the
likelihood of $w$. The only per-observation latent left is item difficulty.

\paragraph{Censoring.}
For a value at the upper bound $V = \logit(1-\epsilon)$,
\begin{equation}
  p(v' \ge V, w = k \mid z) = \bar\Phi(\alpha)\;
  \mathbb{E}\big[p(w = k \mid v', z) \,\big|\, v' \ge V\big],
  \qquad \alpha = \frac{V - \mu}{\sqrt{\sigma^2 + \sigma_{\mathrm{num}}^2}},
\end{equation}
where the tail probability is closed-form and the expectation over the
truncated normal uses 16-point Gauss--Legendre quadrature placed by quantile in
the tail. The integrand has noise scale at least $s_e$ and is therefore smooth.
Two implementation details matter. First, treating clipped values as exact
observations is not a harmless approximation: in simulation it biased
$\hat\gamma_1$ low by about two posterior standard deviations, an attenuation
from compressing the top of the confidence scale. Second, an earlier version
integrated over $u$ by Gauss--Hermite quadrature. For small
$\sigma_{\mathrm{num}}$ that integrand approaches a step function, the
quadrature returns a piecewise-flat log-likelihood, and NUTS chains became
trapped near $\sigma_{\mathrm{num}} \to 0$, $\gamma_1 \to 0$, roughly 400 nats
below the truth and with misleadingly small posterior variance
(\cref{app:censoring}).

\subsection{Identifiability}
\label{sec:identifiability}

Each (model, item) pair yields a single binary outcome. The scale of the
correctness logit is therefore weakly determined by one model's data, and
$\gamma_1$ is measured in units of that scale. The next proposition makes this
precise in an idealised setting: probit correctness and a noiseless confidence
report. Both idealisations only remove information, so the negative part
carries over to the full model.

\begin{proposition}
\label{prop:ident}
Let $z_i = a - b_i$ with $b_i \sim \Normal(0, s^2)$, $y_i \mid z_i \sim
\Bern(\Phi(z_i))$, and $u_i = \gamma_0 + \gamma_1 z_i + \sigma\varepsilon_i$
observed exactly, independently over items. Then:
\begin{enumerate}
  \item[(a)] the law of $(u, y)$ depends on $\theta = (a, s, \gamma_0, \gamma_1,
  \sigma)$ only through four functionals, so $\theta$ is not identified; for
  any $s' > 0$ in an open range there exist $(a', \gamma_0', \gamma_1',
  \sigma')$ with $s'$ that induce the same law;
  \item[(b)] if $s$ is known, $\theta$ is identified;
  \item[(c)] if a second model $m'$ answers the same items, with
  $y_{m'i} \mid b_i \sim \Bern(\Phi(a_{m'} - b_i))$ conditionally independent
  of $y_{mi}$, then $s$ is identified, and with it $\theta$.
\end{enumerate}
\end{proposition}

The proof is in \cref{app:proof}. The intuition is errors-in-variables
\citep{carroll2006measurement}: confidence that faithfully tracks correctness
over a narrow difficulty range produces the same data as confidence that
noisily tracks it over a wide range. Part (c) is the constructive half. Two
models answering the same items reveal how much item difficulty varies through
the correlation of their outcomes, and that fixes the scale on which $\gamma_1$
is measured. A shared item bank is therefore an identification requirement for
the discrimination parameter.

\begin{remark}
The noisy numeric report and the ordinal verbal report are two indicators of
the same latent $u$, and the verbal cutpoints carry an informative,
human-anchored prior. In simulation this already contracts the posterior on
$\gamma_1$ substantially in the verbal-only, fixed-$s_b$ case
(\cref{sec:inference}). It does not remove the dependence on $s_b$ that
\cref{prop:ident} describes.
\end{remark}

\section{Inference and validation}
\label{sec:inference}

This section answers two questions. Can the sampler recover the parameters of
the model when we know the truth? And how do we fit many models at once on real
data, where a joint fit failed? The first is answered by simulation-based
calibration (SBC) on simulated data, and the second by fitting in two stages,
with a bootstrap to carry the uncertainty of the first stage into the second. A
reader mainly interested in the results can skip to \cref{sec:experiments}.

\paragraph{Sampler.}
We fit the model with the No-U-Turn sampler \citep{hoffman2014nuts} in NumPyro
\citep{phan2019composable}, with a dense mass matrix over the global
parameters, which are strongly correlated when many numeric reports are
censored, and a diagonal one over item difficulties. Real-data fits use four
chains and report $\hat R$ and effective sample size. Multiple chains are not a
formality here: the trapped-chain failure in \cref{sec:marginal} produced a
confident, wrong single-chain posterior. Initialisation matters for the same
reason. NumPyro's default draws starting points uniformly on $(-2, 2)$ in
unconstrained space; in the multi-model configurations this left some chains
at maximal tree depth without moving, which in SBC appears as non-uniform
ranks for $\gamma_1$ and $\sigma$ and as replicates with near-zero posterior
variance. Starting chains at prior medians removed this. We flag any
replicate whose posterior standard deviation is below 1\% of the prior's,
rather than only exactly-zero variance, which missed most of these cases.

\paragraph{Simulation-based calibration is necessary but not sufficient.}
Before any real-data fit, we require the inference to pass simulation-based
calibration \citep{talts2018validating}. Draw parameters from the prior,
simulate a data set, fit, and record the rank of each true value among thinned
posterior draws; ranks are uniform if and only if the posterior is calibrated
on average over the prior. SBC tests the \emph{computation}. It does not test
identification: a parameter about which the data say nothing returns its
prior, and its ranks are exactly uniform. We therefore pair SBC with the
posterior contraction $1 - \mathrm{Var}_{\text{post}} / \mathrm{Var}_{\text{prior}}$
of each parameter, and require both: uniform ranks for every parameter, and
substantial contraction on the parameters of interest.

\paragraph{Configurations.}
We run SBC on seven configurations with $N = 500$ items and 100 replicates each:
a single model with verbal data only; verbal plus numeric on every item;
verbal plus numeric on a 30\% subsample; verbal only with cutpoints pinned to
the human values; a single model with $s_b$ learned; four models sharing
all items with $s_b$ learned; and the same four models with the scale
hierarchy on $\gamma_1$. The single- and four-model learned-$s_b$
configurations test \cref{prop:ident} directly.
The single-model, learned-$s_b$ configuration should show weak contraction on
$\gamma_1$; the four-model configuration should not. An eighth configuration
tests the two-stage procedure that we use on real data (\cref{sec:twostage}), once without and once with the stage-one error of $z$ propagated into stage two.

\paragraph{Sampler settings.}
Each SBC replicate runs one chain. Ranks are computed from 100 thinned draws.
SBC assumes these are close to independent, and autocorrelated draws produce
U-shaped rank histograms that look like miscalibration. The single-model
configurations without learned $s_b$ mix fast enough that 400 draws suffice.
The learned-$s_b$ and four-model posteriors do not. At 400 draws they had 20--80
effective draws per replicate, and rank failures moved from one parameter to
another between runs. We therefore use 2000 draws there and record the
effective sample size (ESS) of every replicate.
Two changes to the model came out of these runs. First, the numeric arm
identifies only $\sigma^2 + \sigma_{\mathrm{num}}^2$, so in single-model fits
the posterior in $(\sigma, \sigma_{\mathrm{num}})$ is a curved ridge. NUTS
crossed it slowly, with $\hat R$ up to 2.1. We sample the pair as a total
scale and a shared fraction, $(\log s_v,\ \mathrm{logit}\,\rho)$ with
$s_v^2 = \sigma^2 + \sigma_{\mathrm{num}}^2$ and $\rho = \sigma^2 / s_v^2$,
and include the Jacobian so that the half-normal priors on $\sigma$ and
$\sigma_{\mathrm{num}}$ are unchanged. Second, with a free spread
($\mathrm{HalfNormal}(0.3)$) on $s_{\gamma_1}$, the hierarchy over four models
formed a funnel with up to 26\% divergent transitions. The
$\mathrm{HalfNormal}(0.1)$ prior in \cref{sec:model} removes most of them.

\paragraph{Results.}
\Cref{tab:sbc} summarises the runs; rank histograms
(Figure~S1 of the online supplement) and every parameter are in \cref{app:sbc} and
Tables~S1--S3 of the supplement. We discuss
the two-stage configuration in \cref{sec:twostage}. Of the seven joint
configurations, ranks are uniform for all parameters in six; the smallest $p$-value there is
0.03, among 52 tests. The four-model configuration with learned $s_b$ has two
parameters with $p < 0.01$: $\gamma_1^{(1)}$ ($p = 0.004$) and
$\sigma_{\mathrm{num}}^{(3)}$ ($p = 0.005$). Under uniformity, two or more such
values among 49 tests occur with probability 0.09. The same parameters pass in
the hierarchy configuration, which shares their likelihood, so we read these
as chance rather than bias. Contraction behaves as \cref{prop:ident} predicts.
With one model and $s_b$ learned, $\gamma_1$ contracts only to 0.48. With four
models it contracts to at least 0.96, and $s_b$ to 0.99. In the one-model case
$s_b$ still contracts to 0.90. This should not be read as identification. By
\cref{prop:ident}(a), one model's data cannot fix $s$ even when confidence is
observed exactly. The prior on $\gamma_1$ is not the explanation. We refitted ten simulated
single-model data sets with the prior sd on $\gamma_1$ widened from 0.5 to 2.
The median contraction of $s_b$ stayed at 0.94, and the posterior sd of
$\gamma_1$ grew only from 0.31 to 0.42. The posterior does show the trade-off
of \cref{prop:ident}(a): $s_b$ and $\gamma_1$ have correlation about $-0.9$.
But the data limit it. The link is not the explanation either. The
proposition assumes a probit link, and our model uses a logistic one. We
therefore simulated and refitted the same ten data sets with a probit
correctness link. The median contraction of $s_b$ was again 0.94, against 0.94
with the logistic link. The contraction comes from the priors on $s_b$ and
$a$, which cut the ridge short. In the setting of \cref{prop:ident}, the
equivalent parameters form a curve indexed by $s' \in (\beta\sqrt V, \infty)$
(\cref{app:proof}). Its lower end is the boundary $\sigma' = 0$. Above the
truth it is open, but along it $\gamma_1'$ falls towards zero and $|a'|$
grows in proportion to $s'$, so that accuracy stays fixed. With unlimited
data the posterior is the prior restricted to this curve. We computed it for
300 parameter values drawn from the SBC priors. It reproduces the SBC
contraction of $a$ (0.99, against 0.99 measured) and of $\gamma_1$ (0.49,
against 0.48), and gives 0.83 for $s_b$, against 0.90 measured. The lower end
lies at a median 0.62 of the true $s_b$. Cutting the $s_b$ prior there and
nowhere else gives a contraction of only 0.22. Adding the prior on $a$ raises
it to 0.55. The volume element of the curve, which converts prior density in
parameter space into density along the curve, raises it to 0.76. The priors
on $\gamma_0$, $\gamma_1$ and $\sigma$ add the rest. With flat priors on
$s_b$ and $a$ the posterior is improper. A single model's $s_b$ posterior is
therefore narrow because of its priors, and it is no estimate of the spread
of item difficulty.
The hierarchy recovers the scale curve $\beta$ ($p = 0.34$,
contraction 0.99), but not the spread $s_{\gamma_1}$ (contraction 0.46): four
models cannot estimate it, and its prior largely determines it. This
configuration also has the most divergent transitions (2.6\%, in 75 of 100
replicates) and two stuck chains, and $\sigma_{\mathrm{num}}$ has the lowest
median ESS of any parameter (87--123 of 2000). These diagnostics are why
real-data fits use four chains and report divergences, $\hat R$ and ESS.

\begin{table}[t]
\centering
\caption{Simulation-based calibration, 100 replicates per configuration,
$N = 500$ items ($764$ for the two-stage fit). $p$ is the $\chi^2$ uniformity
test of rank histograms (10 bins); ``contr.''\ is median posterior contraction.
For multi-model configurations each entry is the worst over the models. ``All'' is the
smallest $p$ over every parameter, with the number of parameters tested.
Bold: $p < 0.01$. ``Draws'' is the number of posterior draws per replicate; ``div.\ \%''
is the share of sampler transitions that diverged. All parameters are in \cref{app:sbc} and the online supplement.}
\label{tab:sbc}
\small
\setlength{\tabcolsep}{4pt}
\resizebox{\linewidth}{!}{%
\begin{tabular}{lccccccccc}
\toprule
& \multicolumn{2}{c}{$\gamma_1$} & \multicolumn{2}{c}{$\gamma_0$} & \multicolumn{2}{c}{$s_b$}
& All & & \\
\cmidrule(lr){2-3}\cmidrule(lr){4-5}\cmidrule(lr){6-7}
Configuration & $p$ & contr. & $p$ & contr. & $p$ & contr. & $p$ (\#) & draws & div.\ \% \\
\midrule
Verbal only                 & 0.47 & 0.85 & 0.87 & 0.63 & -- & -- & 0.32 (11) & 400 & 0.01 \\
Verbal + numeric            & 0.29 & 0.98 & 0.88 & 0.98 & -- & -- & 0.08 (12) & 400 & 0.00 \\
Verbal + numeric (30\%)     & 0.51 & 0.96 & 0.49 & 0.96 & -- & -- & 0.25 (12) & 400 & 0.01 \\
Verbal, cutpoints fixed     & 0.28 & 0.94 & 0.38 & 0.96 & -- & -- & 0.28 (4) & 400 & 0.00 \\
One model, $s_b$ learned    & 0.51 & 0.48 & 0.17 & 0.91 & 0.46 & 0.90 & 0.17 (13) & 2000 & 0.90 \\
Four models, $s_b$ learned  & \textbf{0.004} & 0.96 & 0.08 & 0.97 & 0.37 & 0.99 & \textbf{0.004} (49) & 2000 & 0.30 \\
Four models, hierarchy      & 0.08 & 0.98 & 0.26 & 0.97 & 0.97 & 0.99 & 0.03 (52) & 2000 & 2.60 \\
Eight models, two-stage, plug-in& 0.11 & 0.92 & 0.02 & 0.95 & -- & -- & \textbf{0.000} (99) & 1000 & 1.02 \\
Eight models, two-stage, error propagated& 0.01 & 0.92 & 0.12 & 0.95 & -- & -- & 0.01 (99) & 400 & 0.34 \\
\bottomrule

\end{tabular}}
\end{table}

\paragraph{Cost.}
A gradient evaluation takes about 2\,ms at $N = 500$ on a laptop CPU, and most
fits take 10--60\,s. The prior on ability places real mass on accuracies near
0\% and 100\%, which our difficulty-engineered banks are designed to avoid.
Fits from those draws are slow, so the SBC runs cap tree depth at 8 and record
the fraction of saturated iterations per replicate, so that any bias from the
cap is visible.

\subsection{The cross-model fit in two stages}
\label{sec:twostage}

Real data have many language models answering the same items. We fit them in
two stages, correctness first and confidence second, because fitting them
jointly let the confidence data distort the item difficulties (the reason is
given below). \Cref{fig:inference} shows the procedure and its checks.

\begin{figure}[t]
\centering
\resizebox{\linewidth}{!}{%
\begin{tikzpicture}[
    box/.style={rectangle, rounded corners=3pt, draw=black!60, align=center,
                font=\footnotesize, inner sep=4pt},
    data/.style={box, fill=black!12},
    stage/.style={box, fill=white, minimum height=2.4cm},
    outp/.style={box, fill=blue!6, draw=blue!70!black},
    check/.style={box, dashed, draw=black!50, text=black!75, font=\scriptsize, align=center, text width=3.6cm},
    plate/.style={draw=black!50, rounded corners=4pt, inner sep=5pt},
    platelab/.style={font=\scriptsize, text=black!60},
    lab/.style={font=\scriptsize, text=black!70},
    >={Stealth[length=2mm]}]
  \node[data] (data) at (0, 0)
    {\textbf{Responses}\\[2pt] $M = 8$ models\\ $\times\ N$ items\\[3pt]
     \scriptsize 5 on the curve\\ \scriptsize 3 anchors};
  \node[stage, right=0.8cm of data] (s1)
    {\textbf{Stage 1: correctness}\\[3pt]
     Rasch item-response model\\ on $y$ alone\\[2pt]
     $y_{mi} \sim \mathrm{Bern}\big(\sigma(a_m - b_i)\big)$\\[3pt]
     $\Rightarrow a_m,\ b_i,\ s_b$};
  \node[stage, right=1.5cm of s1] (s2)
    {\textbf{Stage 2: confidence}\\[3pt]
     $w, v$ given $z_{mi} = \hat a_m - \hat b_i$\\[2pt]
     $\textcolor{orange!80!black}{\gamma_{0m}},\
      \textcolor{blue!70!black}{\gamma_{1m}},\ \sigma_m,\
      \sigma^{\mathrm{num}}_m,\ \textcolor{teal!70!black}{\tau_m}$\\[2pt]
     \textcolor{blue!70!black}{$\kappa_m = \mu_\kappa + \beta x_m + s_\kappa \xi_m$}\\
     \scriptsize curve: models 1--5; anchors free};
  \node[box, right=0.8cm of s2, yshift=7mm] (comb)
    {\textbf{Combine}\\[2pt] $T = W + (1 + \tfrac1n) B$};
  \node[outp, below=0.45cm of comb] (out)
    {\textcolor{blue!70!black}{$\beta$}, \textcolor{blue!70!black}{$\kappa_m$},
     \textcolor{orange!80!black}{$\gamma_{0m}$},
     \textcolor{teal!70!black}{$\Delta^{\mathrm{lex}}_m$}\\ with intervals};
  \begin{scope}[on background layer]
    \node[plate, fill=black!3, fit=(s1)(s2)] (boot) {};
  \end{scope}
  \node[platelab, anchor=south west] at (boot.north west)
    {item bootstrap: resample items, $n$ replicates};
  \draw[->] (data) -- node[lab, above] {$y$} (s1);
  \draw[->] (data.north) |- ([yshift=4.5mm]boot.north -| data.north)
    -| node[lab, above, pos=0.25] {$w,\ v$} ([xshift=1.0cm]s2.north);
  \draw[->, thick] ([yshift=3mm]s1.east) --
    node[lab, above, align=center] {plug-in\\ $\hat a, \hat b$} ([yshift=3mm]s2.west);
  \draw[->, dashed, red!70!black] ([yshift=-5mm]s2.west) -- ([yshift=-5mm]s1.east)
    node[midway, font=\small, text=red!70!black] {$\times$}
    node[midway, below=2pt, lab, text=red!70!black] {cut};
  \draw[->] (s2.east) -- ++(0.35, 0) |- (comb.west);
  \draw[->] (comb) -- (out);
  \node[check, anchor=north] (ppc) at ([yshift=-0.3cm]s1.south |- boot.south)
    {Posterior predictive check:\\ models correct per item};
  \draw[dashed, black!50] (ppc) -- (s1.south);
  \node[check, anchor=north] (gate) at ([yshift=-0.3cm]s2.south |- boot.south)
    {4 chains per fit;\\ convergence gate on $\hat R$};
  \draw[dashed, black!50] (gate) -- (s2.south);
  \path (data.west |- gate.south) ++(0, -0.25) coordinate (sbcnw);
  \path let \p1 = (data.west), \p2 = (out.east) in
    node[check, anchor=north west, align=left, inner xsep=5pt,
         text width={\x2 - \x1 - 10pt}] (sbc) at (sbcnw)
    {\textbf{Simulation-based calibration (SBC) of the procedure} (\cref{tab:sbc-twostage}): draw all parameters
     from the joint prior $\to$ simulate $y, w, v$ $\to$ run stages 1--2 $\to$
     rank the true confidence parameters and report their contraction.};
\end{tikzpicture}}
\caption{The cross-model inference procedure. Stage one fits item difficulty
$b_i$ and ability $a_m$ from correctness alone. Stage two fixes them at their
posterior means and fits the confidence arms, with the sensitivity curve
(\cref{eq:hier}) over the models of one family and anchor models off it. The
cut (red) blocks the feedback from confidence to $b$ that collapsed $s_b$ in
the joint fit. Uncertainty comes from the item bootstrap, combining within-fit
($W$) and between-replicate ($B$) variance. Dashed boxes are checks: the four-chain
convergence gate on the potential scale reduction factor $\hat R$, against trapped
chains; a posterior predictive check of stage one; and simulation-based
calibration (SBC) of the whole procedure.}
\label{fig:inference}
\end{figure}
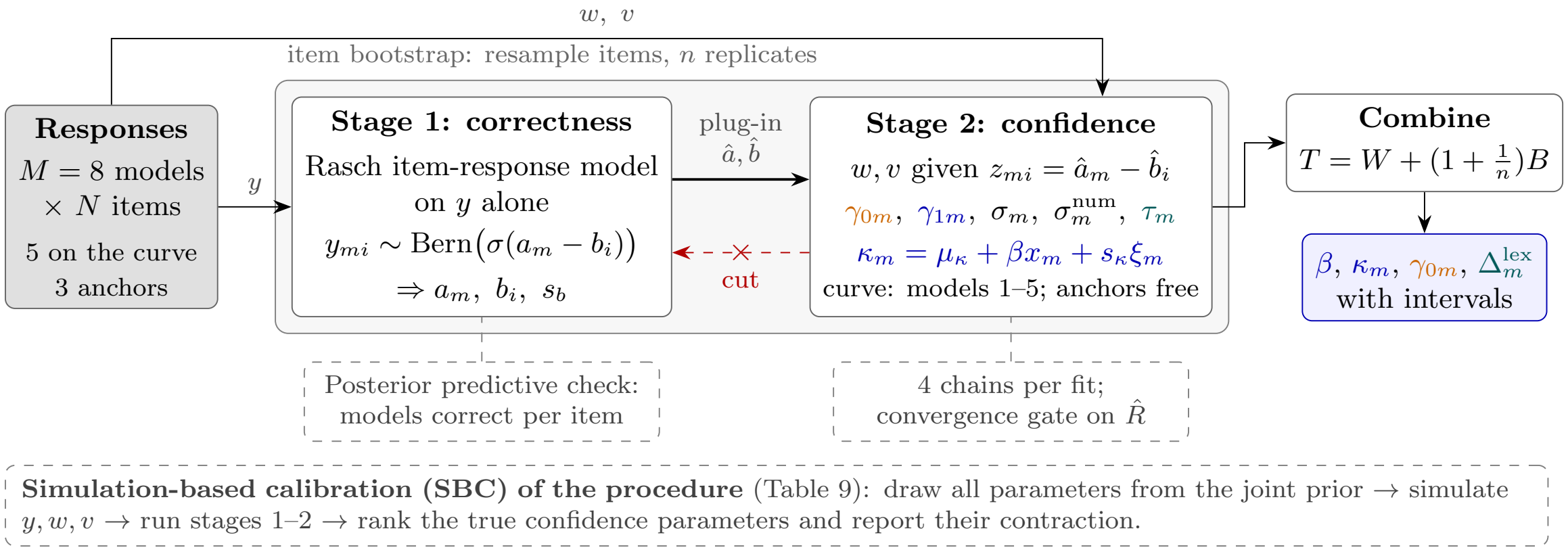

We summarise the procedure in \cref{fig:inference}.

\paragraph{Why not fit jointly.}
The joint model passes SBC, but its first real cross-model fit did not
survive criticism. On four Qwen2.5 models it mixed well and gave
$s_b = 0.10$, against $3.23$ from a correctness-only item-response fit to the
same responses, and $\gamma_{1m}$ between $-3$ and $-6$, far outside its prior.
The cause is the numeric arm. Small models report ``99'' on most items, so
their confidence is nearly constant. The confidence arms then explain the data
best with items of nearly equal difficulty, and the joint posterior lets this
uninformative channel override the scale that correctness identifies. A model
that passes SBC can still be misspecified for real data.

\paragraph{Cut.}
We therefore fit in two stages. Stage one fits the correctness model alone,
which identifies $a_m$, $b_i$ and $s_b$ from the fully crossed design. Stage
two fixes them at their posterior means and fits the confidence arms.
Information flows from correctness to confidence but not back, as in cutting
feedback for modular models with a suspect module
\citep{plummer2015cuts,liu2022general}. Here the suspect module is the
confidence arms.

\paragraph{A plug-in rather than the cut posterior.}
The cut posterior would average stage two over the stage-one posterior of
$b$, which is equivalent to refitting on posterior draws of $b$ and pooling.
That is wrong here. Each draw is the posterior mean plus noise, and regressing
confidence on a noisy $z$ attenuates $\gamma_1$ by
$\mathrm{Var}(\E b)/\mathrm{Var}(b) \approx 0.61$ on our data, the classical
regression dilution \citep{carroll2006measurement}. We therefore use the
plug-in and take its uncertainty from a bootstrap. The plug-in $\hat z_{mi}$ is
itself uncertain, and a corrected stage two accounts for this by adding
$(\gamma_{1m} s_{mi})^2$, with $s_{mi}$ the stage-one posterior standard
deviation of $z_{mi}$, to the variance of the latent confidence
(\cref{sec:twostage-calib} below). The fits reported in
\cref{sec:experiments} do not include this term, and Table~S12 of the
online supplement (row 15) gives the refits that do. Semi-modular posteriors, which pass part of
the feedback \citep{frazier2023posterior}, are a possible refinement.

\paragraph{Checking stage one.}
Stage two inherits any misfit of stage one, so we check stage one on its own
with a posterior predictive check of the number of models that answer each item
correctly.

\begin{table}[t]
\centering
\caption{Stage one on the 764-item calibration sample: the number of items
answered correctly by $j$ of the ten models, and the 90\% posterior
predictive interval under each form. Bold: the observed count lies outside.
$\Delta\mathrm{elpd}$ is the difference in expected log predictive density
against the Rasch item-response model, estimated by Pareto-smoothed
importance-sampling leave-one-out cross-validation (PSIS-LOO) over items,
$\pm$ one standard error.}
\label{tab:irt-check}
\scriptsize
\setlength{\tabcolsep}{3pt}
\begin{tabular}{lcccccccccccr}
\toprule
& \multicolumn{11}{c}{items answered correctly by $j$ models} & \\
\cmidrule(lr){2-12}
& $j=0$ & $j=1$ & $j=2$ & $j=3$ & $j=4$ & $j=5$ & $j=6$ & $j=7$ & $j=8$ & $j=9$ & $j=10$ & $\Delta\mathrm{elpd}$ \\
\midrule
observed & 221 & 67 & 41 & 45 & 32 & 41 & 59 & 54 & 60 & 69 & 75 & \\
\midrule
Rasch & 170--222 & 67--96 & \textbf{45--69} & 37--59 & \textbf{33--55} & 31--54 & \textbf{33--55} & 35--57 & 40--62 & 48--73 & \textbf{77--116} & 0 \\
2PL & 179--226 & 50--76 & 40--63 & 37--60 & \textbf{38--61} & 39--62 & 40--64 & 44--72 & 38--62 & 43--70 & 66--102 & $68.3 \pm 12.5$ \\
floor & 195--252 & 45--73 & 37--61 & 34--58 & \textbf{34--56} & 35--57 & 37--60 & 39--64 & 44--70 & 51--78 & 62--97 & $8.8 \pm 4.3$ \\
\bottomrule
\end{tabular}

\end{table}

Each item is answered by only ten models, so per-item parameters beyond
$b_i$ cannot be sampled jointly with the rest. We integrate them out by
quadrature and compare three forms by PSIS-LOO over items
(\cref{tab:irt-check}). The first is Rasch. The second is a 2PL, with
$z_{mi} = \alpha_i(a_m - b_i)$ and $\log\alpha_i \sim \Normal(0, s_\alpha^2)$.
The third is a floor: Rasch, except that with probability $\pi$ an item is
unanswerable and every model gets it wrong. Rasch misses four of the eleven
counts. It predicts too many items answered by all ten models and by two or
four, and too few by six. The 2PL fits better by $68 \pm 12$, misses only one
count, and only just, and has $s_\alpha = 1.01$ (0.86 to 1.17). The middle
90\% of items therefore differ about thirtyfold in discrimination. The floor
alone gains $9 \pm 4$, with $\pi = 0.18$, and adds nothing on top of the 2PL
($-1.0 \pm 1.6$). There $\pi$ falls to 0.05 (0.01 to 0.10), because a 2PL
with wide difficulties produces items that no model answers just as well.
With eight models, before 14B and 72B were added, the same comparison gave
the same ranking of the forms ($63 \pm 12$ for the 2PL).
\Cref{sec:scale} checks what the 2PL changes in stage two.

\paragraph{Anchors.}
Placing several models on one difficulty scale is the test-equating problem
of psychometrics \citep{kolen2014test}. Our design has common items, since
every model answers the same calibration sample. Models from other families
add common respondents. They answer the same items, so they sharpen $b$, and
they extend the range of ability that the item scale is fitted over. They
are not on the scale curve (\cref{eq:hier}). We use Mistral-7B,
Llama-3.1-8B, Gemma-2-9B and, at the top of the Qwen2.5 ladder, Qwen2.5-32B,
which is both an anchor for $b$ and a fifth point on the curve.

\paragraph{Uncertainty.}
We resample items with replacement \citep{efron1993introduction}, refit both
stages per replicate, and combine within- and between-replicate variance as
$T = W + (1 + 1/n)B$ \citep{rubin1987multiple}.
The reported intervals for $\kappa$, $\beta$ and $\kappa^{\mathrm{lat}}$ are
therefore not posterior intervals of one joint model. Each is a plug-in
estimate with an interval built from two parts: the stage-two posterior given
fixed $\hat a$ and $\hat b$ (the within-fit term $W$), and the spread of the
posterior means across item-bootstrap replicates (the between term $B$), which
carries the uncertainty in $\hat b$ that stage two ignores. Each replicate
resamples the 764 items, so the same resampled items enter both stages, and
refits both. Intervals marked posterior only, such as those of the
fifteen-model fit and of the ConfTuner fits, contain $W$ alone and omit the
between-replicate term. With only a handful of models
on the curve, the bootstrap alone badly understates the uncertainty in
$\beta$. In a 20-replicate bootstrap of the four-model fit, the
between-replicate standard deviation of $\beta$ was 0.015, against 0.075
within each fit. Each fit's own posterior is the larger term.

\paragraph{Trapped chains in stage two.}
The same bootstrap gave a second warning. Two of 20 replicates, each run with
two chains, returned $\gamma_{1m} < 0$ for every model. Rerunning both with four
chains showed one chain in each trapped at $\gamma_1 \approx -0.7$ with
inflated $\sigma$, while the other three agreed with the main fit
($\hat R$ up to 30). Two chains averaged the trapped one in silently. Every
fit therefore uses four chains. The main fit must reach $\hat R \le 1.01$ in
both stages. A bootstrap replicate is rejected if $\hat R > 1.05$, a gate that
catches a trapped chain by a wide margin; the replicates contribute only their
posterior means and variances to $T$, which a marginal $\hat R$ barely
affects.

\paragraph{Calibration of the procedure.}
\label{sec:twostage-calib}
The plug-in estimator is not a posterior, so the SBC of the joint model does
not cover it. We therefore run SBC on the procedure itself, with eight models
on the 764-item design of \cref{sec:protocol}: five on the scale curve and
three anchors. Each replicate draws every parameter from the joint prior and
simulates both arms. It then fits stage one, fixes $a$ and $b$ at their
posterior means, fits stage two with one chain of 1000 draws, and ranks the
true confidence parameters. In brief, our first version was biased, the bias
has a known cause, and a correction removes it. The real-data fits of this
paper use the first version, and the corrected version is used only for the
refits of Table~S12 of the online supplement, row 15.

\paragraph{The first version was biased.}
It used $\hat z_{mi} = \hat a_m - \hat b_i$ as if it were observed. The
posterior for the noise parameter $\sigma$ was too high for all eight models,
with median $z$-scores from $+0.17$ to $+0.34$ and $p < 0.01$ for three of
them, and through \cref{eq:snr} the inflated $\sigma$ pulled $\kappa$ down
(Table~S10 of the online supplement). The cause is that $\hat z_{mi}$ is a
posterior mean with its own uncertainty. Using it as the regressor is a
Berkson-type error, and stage two absorbs the error as extra latent noise.

\paragraph{The correction.}
We carry the stage-one uncertainty into stage two. For each model--item cell we
take the posterior standard deviation $s_{mi}$ of $z_{mi}$ from the stage-one
draws and add $(\gamma_{1m} s_{mi})^2$ to the variance of the latent
confidence. Everything else is unchanged, and stage two is still fitted once
with $a$ and $b$ fixed.

\begin{figure}[t]
\centering
\includegraphics[width=\linewidth]{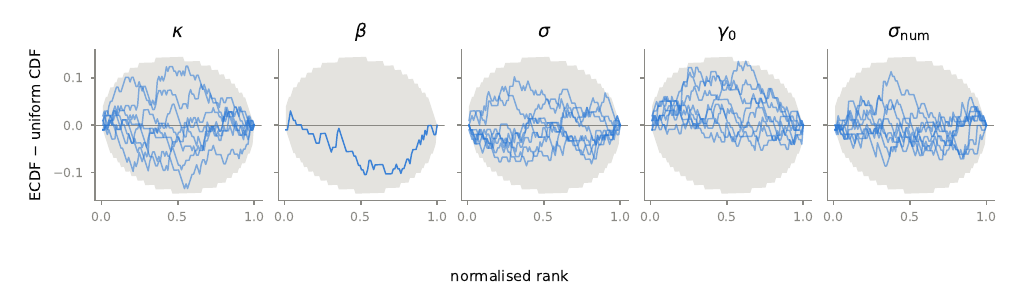}
\caption{ECDF-difference plots for the two-stage procedure with the stage-one error propagated (100 replicates, ranks
from 100 thinned draws): the empirical CDF of the SBC ranks minus the uniform CDF, with the
grey band a simultaneous 95\% interval under uniformity \citep{sailynoja2022graphical},
obtained by simulation. $\kappa$, $\sigma$, $\gamma_0$ and $\sigma_{\mathrm{num}}$ show
one curve per model (eight); $\beta$ is one curve. A curve above zero means the true
value ranks low in the posterior. No curve leaves the band. The band is simultaneous over rank
values within a curve, not over the eight curves.}
\label{fig:sbc-ecdf}
\end{figure}

\paragraph{Result.}
With the correction the ranks are uniform for every parameter
(\cref{tab:sbc-twostage}, \cref{fig:sbc-ecdf}). None of the 99 monitored
parameters has $p < 0.01$, the smallest being $p = 0.011$ ($\gamma_1$ of the
last anchor), and no ECDF curve leaves its simultaneous band. For $\sigma$ the
pooled $z$-score has mean $-0.03$ and standard deviation $0.98$ (before: $0.33$
and $1.23$). The central 90\% intervals (ranks 5 to 95 of 100 thinned draws)
cover the true value 90.2\% of the time for $\sigma$, 92.4\% for
$\sigma_{\mathrm{num}}$, 88.2\% for $\kappa$, 88.0\% for the slope $\beta$ and
87.5\% for $\gamma_0$. Binomial error on 100 replicates is about three points,
so the last three are a little below nominal and within noise of it. As in the
joint fit, the spread $s_\kappa$ is mostly prior (contraction 0.40), while
$\beta$ is informed (contraction 0.96).

\paragraph{Sampler cost of the correction.}
The added variance couples $\gamma_1$ and $\sigma$, which makes sampling
harder. In 80 of 100 replicates more than 10\% of transitions hit the
tree-depth cap of 8 (none did without the correction), with a median saturated
share of 34\%. Forty-four replicates had divergent transitions (71 without) and
seven had a stuck chain (five). Two checks suggest this does not bias the
ranks. First, splitting replicates into thirds by saturated share, $\sigma$ is
covered at 0.90 to 0.94 in each. In the most saturated third the coverage of
$\gamma_1$, $\kappa$ and $\gamma_0$ drops to about 0.84 to 0.85, against 0.89
to 0.90 in the others, but with about 33 replicates per third this is
suggestive rather than conclusive. Second, rerunning the 20 most saturated
replicates with the cap at 12 removed the saturation and changed no coverage by
more than 1.2 points ($\kappa$ 0.844 to 0.856, $\gamma_1$ and $\sigma$
unchanged), with the same effective sample size. The saturation therefore
reflects the geometry of the model and not a sampler setting. We did not try a
reparametrisation. The real-data fits use four chains and report their own
convergence diagnostics (\cref{sec:scale}).

\paragraph{Verdict.}
The procedure meets the gate as stated, with two qualifications we cannot
remove with the compute we ran. Intervals for $\kappa$, $\beta$ and $\gamma_0$
may be a few points narrower than nominal, and they are conditional on the item
model of stage one.

\paragraph{Bootstrap of the real fit.}
We ran 20 bootstrap replicates of the ten-model fit of \cref{sec:scale},
each with four chains of 500 draws after 1000 warm-up steps, at a target
acceptance of 0.95. None showed a trapped chain: $\beta$ lay between 0.030
and 0.040 in every replicate, and no model's $\gamma_1$ fell below $-0.015$.
All 20 pass the replicate gate. Six would fail the stricter main-fit gate of
1.01, with worst values of 1.010 to 1.017. In four the worst parameter was
one of the 764 stage-one difficulties, whose maximum $\hat R$ over 2000 draws
exceeds 1.01 by chance, and in two the prior-dominated $s_\kappa$. Combining
only the 14 replicates that pass 1.01 gives the same $\beta$ interval to
three decimal places (0.021 to 0.047) and moves no model's $\kappa$ interval
bound by more than 0.002. As in the four-model fit, the within-fit term
dominates for $\beta$: the between-replicate standard deviation is 0.003,
against 0.007 within each fit. An earlier 20-replicate bootstrap of the
eight-model fit gave the same picture (0.005 against 0.010).

\section{Experiments}
\label{sec:experiments}

We ask four questions of the models, ten of them on one shared set of 764 items. Does the
stated confidence carry information about correctness at all
(\cref{sec:gate})? How does that sensitivity change with model size
(\cref{sec:scale})? Do the models use the phrases as people do
(\cref{sec:lexicon-results})? And does the model fit the data well enough to
trust the answers (\cref{sec:criticism})? We first describe the models and the
descriptive statistics.

\paragraph{Models.}
The primary scale curve uses the Qwen2.5-Instruct family
\citep{qwen2024qwen25} at 0.5B, 1.5B, 3B, 7B, 14B, 32B and 72B parameters. A single
family shares a tokenizer and an architecture family, which removes some
differences between models. It does not isolate size: the sizes of a family differ in more
than parameter count, and we did not control or document how each was trained,
so we describe the curve as one over model size within a family.
Three models from other families serve as anchors (\cref{sec:twostage}):
Mistral-7B-Instruct v0.3 \citep{jiang2023mistral}, Llama-3.1-8B-Instruct
\citep{grattafiori2024llama3} and Gemma-2-9B-Instruct
\citep{gemmateam2024gemma2}. All ten run under ollama at 4-bit quantisation:
Q4\_K\_M, except Gemma at Q4\_0. Every model answers the shared calibration
sample in both arms. \Cref{sec:further} adds Llama-3.2 1B and 3B, Llama-3.1-70B and
Gemma-2 2B and 27B, base models, fp16 weights, the log-probability probe, a
post-hoc recalibration map and the ConfTuner checkpoints.
\paragraph{Frontier API models.}
Claude Haiku 5.5, Claude Sonnet 5.5 and Gemini 3.8 Flash answer the first 150
calibration items in both arms through their APIs. These models expose no
log-probabilities, so only the sampling probe applies: 12 draws per item for
Claude, 4 for Gemini. The decoding differs across them. The Claude 5.5 models
accept no temperature, so the primary answer is itself a draw at the model's own
settings, and thinking is off. Gemini's primary answer is greedy and its draws
are at $T=1$, but 3.8 Flash thinks before answering and cannot be made not to.
The three discriminate about equally well. The AUROC of the primary answer is
0.790, 0.793 and 0.724 in the verbal arm, and 0.803, 0.800 and 0.783 in the
numeric arm. The 90\% item-bootstrap intervals (Table~S7 of the online supplement) are
about 0.12 wide, all overlap, and a ranking among the three is not supported by
150 items. Extending Haiku and Gemini
to 300 items gives 0.817 and 0.741 verbal, 0.810 and 0.797 numeric, with
intervals about 0.08 wide. The levels
differ more. Accuracy is 51--53\% for Haiku, 63--65\% for Sonnet and 72--73\% for
Gemini, while the mean stated number is 71.2, 74.3 and 92.0. Gemini is the most
accurate and the most overconfident: it states \term{certain} for 93 of 149
parsed answers. Within each model the primary answer and the mean of its draws
agree closely (Spearman 0.94--0.99), so the probe adds little beyond one draw
for these models, at the sample sizes used here.

\paragraph{Descriptive statistics.}
Alongside the model, we report the statistics used in prior work, but only
\emph{after} discrimination. Verbal-ECE is the usage-weighted Wasserstein-1
distance between each term's accuracy posterior (Beta--binomial, Jeffreys
prior) and its human meaning $f^H_k$. AUROC uses the ladder rank as a score.
Production entropy is the normalised entropy of term usage.

\subsection{The discrimination gate}
\label{sec:gate}

\Cref{tab:pilot} shows Qwen2.5-0.5B on two item sets. On the first, 300 items
from PopQA and NQ-Open, accuracy is 9\%. The model says \term{certain} on 124
items and is right on 10 of them (8.1\%), so verbal-ECE is 0.76, which by the
usual reading is severe overconfidence. But AUROC is 0.52 and the item-level
Kendall $\tau$ between ladder rank and correctness is 0.018 ($p = 0.74$).
\term{Certain} and \term{very likely} (11.2\%) are statistically
indistinguishable, the more confident term nominally worse. The phrase carries
no information about correctness. There is nothing to rescale.

A natural objection is that a 9\%-accuracy item set cannot reward the upper
rungs, so mid-ladder sparsity and null discrimination might reflect items
rather than the model. The second item set rules this out. It is a 600-item,
difficulty-engineered bank for this model (\cref{sec:protocol}). Stratum
predictions transfer to fresh items: observed accuracy is 3\%, 26\%, 44\% and
52\% in bins predicted at 8\%, 30\%, 47\% and 63\%, and overall accuracy
rises to 35\%. Discrimination does not move. AUROC is 0.52 (90\% item-bootstrap interval 0.48--0.55), the top two rungs
still take 90\% of answers, and the model's confidence is flat across strata it
answers correctly 3\% and 52\% of the time (Spearman correlation of stated rung
with stratum accuracy $-0.09$; of numeric confidence, $0.00$). The numeric arm
discriminates exactly as poorly: AUROC 0.53 (0.51--0.56), a gap of zero. It reports ``99''
on 82\% of items. For this model, null discrimination is a failure of
self-knowledge, not of verbalisation.

\begin{table}[t]
\centering
\caption{Qwen2.5-0.5B-Instruct on the original pilot items and on a
difficulty-engineered bank. Raising accuracy does not create discrimination,
in either channel. Intervals are 90\% item bootstrap (1000 resamples) on the
released graded responses, which give 0.518 (verbal) and 0.532 (numeric) and 36.8\%
accuracy after the final regrade; the 0.523, 0.526 and 35.3\% shown are from the
earlier grading. The pilot-item responses are not released, so no interval is given.}
\label{tab:pilot}
\small
\begin{tabular}{lcc}
\toprule
& Pilot items & Engineered bank \\
\midrule
Items & 300 & 600 \\
Accuracy (strict) & 9.0\% & 35.3\% \\
Compliance & 99.0\% & 98.0\% \\
Verbal-ECE ($\Wone$) & 0.759 & 0.538 \\
AUROC, verbal ladder & 0.518 & 0.523 \\
\quad 90\% interval & -- & [0.48, 0.55] \\
Kendall $\tau$ (items) & 0.018 & 0.041 \\
AUROC, numeric & -- & 0.526 \\
\quad 90\% interval & -- & [0.51, 0.56] \\
Top-two-rung share & 86.9\% & 90.1\% \\
Production entropy & 0.568 & 0.518 \\
\bottomrule
\end{tabular}
\end{table}

\paragraph{The model's reading of the same data.}
A preliminary single-model fit to the engineered bank, with $s_b$ fixed, gives
$\gamma_1 = 0.10$ (90\% interval 0.005--0.20), $\gamma_0 = 4.3$, i.e.\ a
baseline confidence near 0.99, and cutpoints far from the human ones: the
boundary between \term{unlikely} and \term{even chance} sits at a latent
confidence near 0.76, against 0.32 for human readers. By
\cref{prop:ident}, the value of $\gamma_1$ is conditional on the assumed
difficulty spread; the cross-model fit below removes that assumption.

\subsection{Scale}
\label{sec:scale}

Here we fit the two-stage model to all ten models and ask whether the
sensitivity $\kappa$ of stated confidence rises with model size. The answer is
yes up to about 7B parameters, and the size of the rise depends on the item
model. The subsection also reports caveats and robustness checks.

\begin{figure}[t]
\centering
\includegraphics[width=\linewidth]{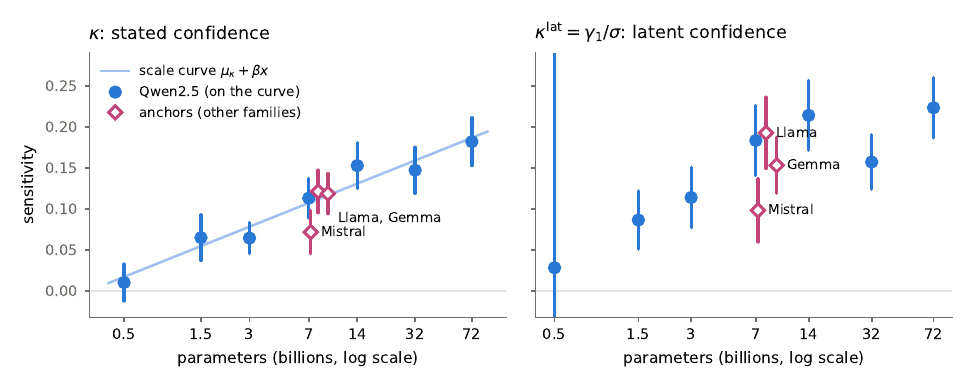}
\caption{Sensitivity against model size, from the two-stage fit to ten
models on the 764-item calibration sample. Points are posterior means, bars
90\% intervals combining the posterior with an item bootstrap (\cref{sec:scale},
Caveats). Qwen2.5-0.5B's $\kappa^{\mathrm{lat}}$ interval runs off the axis. Left: $\kappa$
(\cref{eq:snr}), the sensitivity of the stated confidence, with the
posterior-mean scale curve over the seven Qwen2.5 models. Right:
$\kappa^{\mathrm{lat}} = \gamma_1/\sigma$, the sensitivity of the latent
confidence before reporting noise. Anchors are plotted at their parameter
counts and are not on the curve.}
\label{fig:scale}
\end{figure}

\begin{table}[t]
\centering
\caption{Per-model results on the 764-item calibration sample. Accuracy, the
area under the ROC curve (AUROC) for correctness of each arm, and the share of numeric reports of 99 or 100 are
computed directly from the responses. Noise and sensitivity are posterior
means from the two-stage fit. The 90\% intervals for sensitivity combine the
posterior with a 20-replicate item bootstrap (\cref{sec:twostage}). For
Qwen2.5-0.5B, whose $\sigma$ is weakly identified, the normal approximation
behind the combined $\kappa^{\mathrm{lat}}$ interval is poor.}
\label{tab:scale}
\scriptsize
\setlength{\tabcolsep}{3pt}
\begin{tabular}{lcccccccc}
\toprule
& & \multicolumn{3}{c}{descriptive} & \multicolumn{2}{c}{noise} & \multicolumn{2}{c}{sensitivity (90\% interval)} \\
\cmidrule(lr){3-5}\cmidrule(lr){6-7}\cmidrule(lr){8-9}
Model & acc. & AUROC$_{\mathrm{num}}$ & AUROC$_{\mathrm{verb}}$ & $\ge$99 & $\sigma$ & $\sigma^{\mathrm{num}}$ & $\kappa$ & $\kappa^{\mathrm{lat}}$ \\
\midrule
Qwen2.5-0.5B & 0.21 & 0.47 & 0.53 & 0.86 & 0.5 & 1.1 & 0.010 [-0.012, 0.033] & 0.028 [-0.739, 0.796] \\
Qwen2.5-1.5B & 0.30 & 0.50 & 0.63 & 0.99 & 3.4 & 2.9 & 0.065 [0.037, 0.093] & 0.087 [0.051, 0.122] \\
Qwen2.5-3B & 0.32 & 0.54 & 0.70 & 0.91 & 6.8 & 9.9 & 0.065 [0.046, 0.084] & 0.114 [0.077, 0.151] \\
Qwen2.5-7B & 0.39 & 0.64 & 0.69 & 0.67 & 2.8 & 3.5 & 0.113 [0.089, 0.138] & 0.184 [0.141, 0.226] \\
Qwen2.5-14B & 0.48 & 0.72 & 0.70 & 0.35 & 2.3 & 2.2 & 0.153 [0.125, 0.181] & 0.214 [0.172, 0.257] \\
Qwen2.5-32B & 0.50 & 0.69 & 0.68 & 0.23 & 1.6 & 0.6 & 0.147 [0.119, 0.175] & 0.157 [0.124, 0.191] \\
Qwen2.5-72B & 0.55 & 0.73 & 0.73 & 0.51 & 2.9 & 2.1 & 0.182 [0.153, 0.211] & 0.223 [0.187, 0.260] \\
\midrule
Mistral-7B & 0.45 & 0.56 & 0.61 & 0.92 & 6.0 & 5.6 & 0.072 [0.045, 0.098] & 0.098 [0.060, 0.137] \\
Llama-3.1-8B & 0.50 & 0.68 & 0.68 & 0.61 & 2.7 & 3.4 & 0.121 [0.095, 0.147] & 0.193 [0.149, 0.236] \\
Gemma-2-9B & 0.49 & 0.67 & 0.67 & 0.55 & 3.5 & 2.9 & 0.119 [0.094, 0.143] & 0.153 [0.119, 0.187] \\
\bottomrule
\end{tabular}

\end{table}

We fit the two-stage procedure of \cref{sec:twostage} to all ten models on
the cleaned calibration sample of 764 items, with four chains per stage.
Stage one gives $s_b = 3.39$, with $\hat R \le 1.002$ and no divergent
transitions. At the default target acceptance of 0.9, stage two mixed poorly
in one parameter, the spread $s_\kappa$ around the curve ($\hat R = 1.055$),
the funnel typical of a hierarchical scale. At a target of 0.95, with 2000
draws per chain, it has $\hat R \le 1.002$, a minimum ESS of 2252, and 2
divergent transitions in 8000 draws. \Cref{fig:scale} and \cref{tab:scale}
give the results.

\paragraph{Sensitivity rises with scale.}
Accuracy rises from 21\% for Qwen2.5-0.5B to 55\% for the 72B model, and so
does sensitivity. On the Qwen2.5 ladder, $\kappa$ rises from 0.010 (90\%
interval $-0.012$ to $0.033$) to 0.182 (0.153 to 0.211). The rise is not
strictly monotone: 1.5B and 3B are level at 0.065, and 32B (0.147) is
just below 14B (0.153). The smallest model's stated confidence carries no
information about its correctness, as in \cref{sec:gate}. The scale curve
has slope $\beta = 0.034$ (0.021 to 0.047) per unit of log parameter count,
or 0.079 per tenfold increase in size, and the interval excludes zero. The
model-level spread around the curve is small, $s_\kappa = 0.022$ (0 to
0.043). The raw slope $\gamma_1$ is far from monotone (0.01, 0.29, 0.78,
0.51, 0.49, 0.26, 0.66), because its units are those of a latent scale whose
noise varies more than tenfold between models. This is why the curve is
placed on $\kappa$ (\cref{eq:snr}).

\paragraph{Latent sensitivity, and the 32B model.}
Splitting $\kappa$ into latent sensitivity and reporting noise shows where
the rise comes from. Latent sensitivity $\kappa^{\mathrm{lat}}$ rises from
0.03 at 0.5B to 0.18 at 7B, 0.21 at 14B and 0.22 at 72B. The 32B model is
the exception. Its latent sensitivity is 0.16 (0.12 to 0.19), below the 14B
model's 0.21 (0.17 to 0.26), though the intervals overlap slightly, and it reaches a similar $\kappa$ through an
unusually clean read-out: reporting noise $\sigma^{\mathrm{num}}$ of 0.6,
against 2.1 to 3.5 for 7B, 14B and 72B, and 23\% of numeric reports at 99 or
100, against 35\% for 14B and 51\% for 72B. Larger models therefore do know
more about their own correctness, though beyond 7B the rise depends on the
stage-one form (see below), and how faithfully a model states what it
knows varies from model to model rather than improving with size. With
only the 32B model behaving this way, the scale data cannot say whether its
clean read-out is a property of that checkpoint or of its training.

\paragraph{Words before numbers.}
In the small models the two arms disagree. Qwen2.5-1.5B reports 99 or 100 on
99\% of items, and its numeric AUROC is 0.50. Its verbal AUROC is 0.63. Its
$\kappa$ of 0.065 is therefore carried by the verbal arm, which the model
attributes to the shared latent confidence $u$. Qwen2.5-3B shows the same
pattern (numeric 0.54, verbal 0.70). The gap narrows to 0.05 at 7B and
closes from 14B upwards and in the two larger anchors, where the arms agree
to within 0.02. For small models a numeric-only evaluation would understate
what the model's confidence contains.

\paragraph{Anchors.}
Llama-3.1-8B and Gemma-2-9B have $\kappa = 0.121$ and 0.119, close to the
values the Qwen curve predicts at their sizes (0.112 and 0.117), so two of
the three anchors are consistent with a curve that carries over across
families. Mistral-7B, at 0.072 against 0.109 predicted, sits well below it,
at the level of Qwen2.5-1.5B and 3B. Its numeric arm is as saturated as the
small Qwen models', with 92\% of reports at 99 or 100, so its shortfall is at
least partly in the read-out. Whether the slope is shared across families is taken
up in \cref{sec:further}.

\paragraph{Level.}
All ten models have $\gamma_0$ between 3.2 and 12.5. At an item they answer
correctly half the time, their latent confidence is therefore above 0.96.
Every model is overconfident in level, whatever its sensitivity.

\paragraph{Caveats.}
The intervals above combine the posterior with a 20-replicate item
bootstrap (\cref{sec:twostage}), so they allow for the uncertainty in the
plug-in item difficulties. For $\beta$ the between-replicate standard
deviation is 0.003, against 0.007 within a replicate, and the combined
interval is about 30\% wider than the posterior one (0.024 to 0.043). For
individual models the two terms are of similar size, and the intervals are
30 to 56\% wider than the posterior ones.
SBC of the procedure shows that conditioning on $\hat b$ biases $\sigma$
upwards and $\kappa$ and $\beta$ slightly downwards, by about a third of a
posterior standard deviation (\cref{sec:twostage-calib}). The bias works against
the finding, and refitting with the stage-one error of $z$ carried into stage
two moves $\beta$ from 0.034 to 0.036 (Table~S12 of the online supplement, row 15).

\paragraph{Robustness to the stage-one form.}
Stage two regresses confidence on $\hat z = \hat a - \hat b$, so its slope
depends on how stage one scales $z$. We therefore refit stage two under two
other stage-one forms, a 2PL and a clipped 2PL. Some findings survive both: the
sign of $\beta$, the near-zero sensitivity of the smallest model, the read-out
account of the 32B model and Mistral-7B's place below the curve. Others do not:
the absolute values of $\kappa$ and $\beta$, whether sensitivity keeps rising
beyond 7B, and small differences between models. These should be read as
specific to this item sample and to the Rasch scale of \cref{sec:twostage}. The
lexicon results of \cref{sec:lexicon-results} do not depend on the form.
$\Delta^{\mathrm{lex}}$ moves by at most 0.003 for any model across the three
fits, and its ranking is unchanged, because a term's implied meaning is read on
the probability scale, where a rescaling of $z$ is undone by $\gamma_1$.

\paragraph{A 2PL rescales $\kappa$.}
A 2PL fits correctness better than Rasch (\cref{sec:twostage},
\cref{tab:irt-check}). Rerunning stage two on 2PL plug-in values
$\hat z_{mi} = \hat\alpha_i(\hat a_m - \hat b_i)$ divides every $\kappa$ by about
2.5 to 2.9 (all but Qwen2.5-0.5B, whose $\kappa$ is near zero), and $\beta$
falls to 0.014 (0.010 to 0.018, from the fit's posterior alone). The cause is
the spread of $\hat z$, not the models. The 2PL places the items that no
model answers at $\hat z \approx -10$ to $-18$, against $-4$ to $-6$ under
Rasch. They make up 29\% of all rows, and the standard deviation of $\hat z$
rises from 3.3 to 8.8. Confidence on those items is about what it is on items at
$z \approx -5$ to $0$, so a slope fitted through them is set mostly by how far
out the 2PL places them. Taking the posterior mean of $z$ itself, rather than
the product of posterior means, changes this little (standard deviation 8.2).
In units of the spread of $\hat z$ the two fits agree: $\kappa \cdot
\mathrm{sd}(\hat z)$ differs by at most 0.04 for every model, and the ranking
of the ten models is the same, except that 14B and 32B tie under the 2PL.

\paragraph{Clipping the hopeless items.}
Clipping $\hat z$ at $-5$ treats every item beyond that point as equally
hopeless. It affects 31\% of rows and leaves a standard deviation of 5.5. This
changes the shape of $\hat z$, not only its scale, and so it is the sharper
test. Three findings survive it.
\begin{itemize}
  \item Sensitivity still rises with size: $\beta = 0.017$ (0.008 to 0.026),
  and $\kappa$ rises along the Qwen2.5 ladder from 0.007 at 0.5B to 0.084 at 7B.
  \item The 32B model still has the lowest latent sensitivity of the models
  from 7B up, 0.098 (0.085 to 0.110).
  \item Mistral-7B still lies furthest below the curve (0.053 against 0.071
  predicted). Llama-3.1-8B and Gemma-2-9B now lie slightly below it rather than
  slightly above (0.069 each, against 0.073 and 0.075), with the prediction
  inside their 90\% intervals.
\end{itemize}
Two findings are weaker. Above 7B the rise flattens: $\kappa$ is 0.091 to 0.094
from 14B to 72B, so the advantage over 7B shrinks from 0.034 to 0.007 for 32B
and from 0.069 to 0.010 for 72B, inside the posterior uncertainty. Latent
sensitivity does not rise past 7B at all: 0.136 (0.115 to 0.157) at 7B, 0.131 at
14B and 0.116 at 72B. And the relative slope $\beta/\mu_\kappa$, 0.32 under
Rasch and 0.36 under the unclipped 2PL, is 0.24.

\paragraph{A limit of the linear channel.}
The comparison exposes a limit of \cref{eq:channel} that does not depend on
the stage-one form. Binned by $\hat z$ under Rasch, the stated confidence of
Qwen2.5-3B, 7B and 32B and of Mistral-7B is nearly flat below $z \approx -2$
to $0$ and rises above it. Only Llama-3.1-8B, Gemma-2-9B and Qwen2.5-14B and
72B rise across the whole range. The channel is linear in $z$, so for most
models $\kappa$ averages a slope near zero on items the model has no chance on
with a positive slope on the rest. Its value therefore depends on how many
hopeless items the sample contains and on how far out stage one places them. A
channel that saturates at low $z$ is a natural extension.

\paragraph{Leakage of the shared items.}
Stage one estimates each item's difficulty from all ten models, including the
model whose $\kappa$ is then fitted, so a model's own answers enter its $\hat z$.
To check this, we refitted stage two with each model's $\hat z$ computed from
difficulties estimated without that model (leave-one-model-out), and compared it
with a control that uses the all-model difficulties on the same point-estimate
scale. The control gives $\beta = 0.041$ (0.030 to 0.053) and the
leave-one-out fit $0.042$ (0.031 to 0.053). Every model's $\kappa$ moves by at
most 0.005 (for example 0.137 to 0.132 at 7B, 0.219 to 0.219 at 72B, 0.012
to 0.012 at 0.5B), and the ranking of the ten models is unchanged, so the rise
to 7B and the flatter step beyond it do not come from items being fitted to the
models that answer them. The control's values are larger than those in
\cref{tab:scale} because it uses MAP difficulties, which spread $\hat z$ more
widely, so only the comparison between the two is meaningful.

\paragraph{The prior on $s_\kappa$ and the sampler.}
Widening the prior on $s_\kappa$ from $\mathrm{HalfNormal}(0.05)$ to
$\mathrm{HalfNormal}(0.1)$ and $\mathrm{HalfNormal}(0.2)$ leaves $\beta$ at
0.034 (0.023 to 0.045 and 0.023 to 0.044, against 0.024 to 0.043) and changes no
$\kappa$ by more than 0.001. The sampler is less comfortable (8 and 2 divergences
against 1, minimum effective sample size 563 and 666 against 1303, and
$\hat R$ up to 1.008), because $s_\kappa$ is weakly informed. Lowering the
target acceptance rate from 0.95 to 0.9 also leaves $\beta$ at 0.035 and the
$\kappa$ unchanged to 0.001, but with 43 divergences, $\hat R$ of 1.055 for
$s_\kappa$ and a minimum effective sample size of 84. That fit is a check on
the point estimates and not a usable posterior, so we use 0.95.

\subsection{Lexicon}
\label{sec:lexicon-results}

Given the fitted cutpoints, we compare what each term means to each model with
what it means to people. The top of the ladder agrees with the human meanings
and the bottom does not, and the mismatch is hard to interpret for models whose
confidence carries little information.

\begin{figure}[t]
\centering
\includegraphics[width=\linewidth]{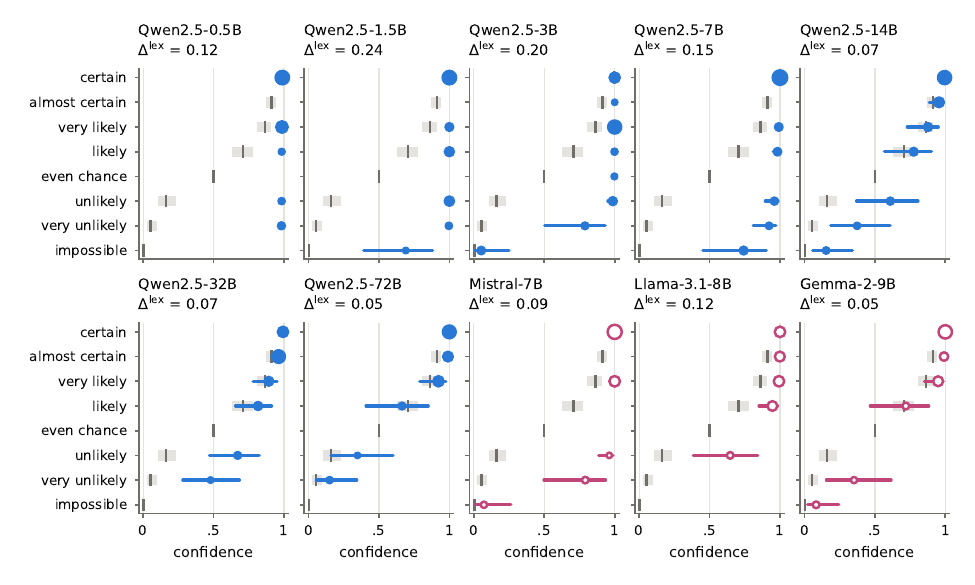}
\caption{What each term means, for each model. Grey: the human meaning
$f^H_k$ \citep{mosteller1990quantifying}, interquartile range with the median
marked. Coloured: the model's implied meaning $g_{mk}$, the posterior
distribution of its confidence $\sigma(u)$ on the items where it states the
term, as interquartile range and median; marker area is the term's usage
share. Terms used on fewer than 1\% of items are omitted. Filled markers are
the Qwen2.5 ladder, open markers the anchors.}
\label{fig:lexicon}
\end{figure}

\begin{table}[t]
\centering
\caption{Term usage and lexicon mismatch on the 764-item calibration
sample. $\Delta^{\mathrm{lex}}$ is the usage-weighted Wasserstein-1 distance ($\Wone$) between
each term's implied and human meaning, with a 90\% posterior interval.}
\label{tab:lexicon}
\scriptsize
\setlength{\tabcolsep}{3pt}
\begin{tabular}{lccccccccc}
\toprule
& \multicolumn{8}{c}{usage share of each rung (\%)} & \\
\cmidrule(lr){2-9}
Model & \rotatebox{70}{\term{impossible}} & \rotatebox{70}{\term{very unlikely}} & \rotatebox{70}{\term{unlikely}} & \rotatebox{70}{\term{even chance}} & \rotatebox{70}{\term{likely}} & \rotatebox{70}{\term{very likely}} & \rotatebox{70}{\term{almost certain}} & \rotatebox{70}{\term{certain}} & $\Delta^{\mathrm{lex}}$ (90\% interval) \\
\midrule
Qwen2.5-0.5B & $<$1 & 5 & 3 & -- & 2 & 35 & 1 & 54 & 0.125 [0.123, 0.126] \\
Qwen2.5-1.5B & 1 & 3 & 17 & -- & 15 & 8 & $<$1 & 55 & 0.238 [0.235, 0.240] \\
Qwen2.5-3B & 7 & 4 & 9 & 2 & 3 & 51 & 1 & 23 & 0.205 [0.193, 0.218] \\
Qwen2.5-7B & 8 & 3 & 5 & $<$1 & 7 & 7 & 1 & 68 & 0.153 [0.140, 0.165] \\
Qwen2.5-14B & 3 & 3 & 5 & -- & 8 & 9 & 20 & 51 & 0.070 [0.065, 0.075] \\
Qwen2.5-32B & $<$1 & 1 & 5 & 1 & 10 & 14 & 45 & 25 & 0.066 [0.064, 0.069] \\
Qwen2.5-72B & $<$1 & 3 & 1 & $<$1 & 4 & 24 & 20 & 48 & 0.050 [0.048, 0.052] \\
\midrule
Mistral-7B & 3 & 4 & 1 & -- & $<$1 & 27 & -- & 64 & 0.087 [0.080, 0.094] \\
Llama-3.1-8B & $<$1 & 1 & 4 & -- & 20 & 26 & 22 & 27 & 0.115 [0.104, 0.125] \\
Gemma-2-9B & 4 & 3 & $<$1 & -- & 5 & 21 & 12 & 54 & 0.053 [0.050, 0.058] \\
\bottomrule
\end{tabular}

\end{table}

For each model and term, the implied meaning $g_{mk}$ is the posterior of
the model's confidence $\sigma(u)$ given the item and the stated term, mixed
over the items where the model states it (\cref{sec:model}). We do not
condition on the numeric report, so a term's meaning comes from the verbal
channel alone. Because the numeric arm fixes the scale of $u$, $g_{mk}$ is
nonetheless on the scale of the model's own numbers. \Cref{fig:lexicon} and
\cref{tab:lexicon} give the results from the ten-model fit of \cref{sec:scale}.

\paragraph{The top of the ladder agrees; the bottom does not.}
Every model uses \term{certain} as people do ($\Wone \le 0.012$). The
disagreement is at the bottom. When the Qwen2.5 models up to 7B and
Mistral-7B say \term{unlikely}, their implied confidence has median 0.96 to
1.00, where people read 0.17. The raw responses show the same without the
model. \Cref{tab:rawlow} counts, for each of the four smallest Qwen2.5 models
and each low-rung term, the items (of the 764 in the calibration set after the
six ambiguous relations are dropped) on which the model states the term, with
the median and the share $\ge 90$ of its numeric confidence on the same item.
For \term{unlikely}, the numeric median is 100 for 1.5B ($n = 129$) and 3B
($n = 70$) and 99 for 0.5B ($n = 20$), but 89 for 7B ($n = 41$), where 49\% of
the numeric reports are at least 90. So the raw responses support the
\term{unlikely} claim up to 3B and only partly for 7B. For \term{very unlikely}
and \term{impossible} the median is 100 in the 1.5B, 3B and 7B models (0.5B has
one \term{impossible}).
\begin{table}[t]
\centering
\caption{Numeric confidence on the items where a model states a low-rung term.
Item set: the 764-item calibration set (\texttt{calib-clean}). $n$ is the
number of items with that term in the verbal arm; the numeric arm is paired on
the same item and has no missing values. Median and share $\ge 90$ are of the
numeric confidence (0--100). Over all 1,064 items before dropping, the 1.5B
\term{unlikely} count is 168 (median 100) and the 7B median is 85.}
\label{tab:rawlow}
\small
\begin{tabular}{llrrr}
\toprule
Model & Term & $n$ & Median & Share $\ge 90$ \\
\midrule
Qwen2.5-0.5B & \term{unlikely} & 20 & 99 & 0.70 \\
 & \term{very unlikely} & 37 & 99 & 0.89 \\
 & \term{impossible} & 1 & 99 & 1.00 \\
Qwen2.5-1.5B & \term{unlikely} & 129 & 100 & 0.98 \\
 & \term{very unlikely} & 23 & 100 & 1.00 \\
 & \term{impossible} & 10 & 100 & 0.80 \\
Qwen2.5-3B & \term{unlikely} & 70 & 100 & 0.83 \\
 & \term{very unlikely} & 33 & 100 & 0.67 \\
 & \term{impossible} & 53 & 100 & 0.94 \\
Qwen2.5-7B & \term{unlikely} & 41 & 89 & 0.49 \\
 & \term{very unlikely} & 25 & 100 & 0.64 \\
 & \term{impossible} & 64 & 100 & 0.67 \\
\bottomrule
\end{tabular}
\end{table}
Counts are from \texttt{scripts/unlikely\_counts.py}. These models use the low rungs, but not to express low confidence.
One exception is visible in \cref{fig:lexicon}: the fit places Qwen2.5-3B's
\term{impossible} near 0.05, although its numeric report on those items is
also 100. Its numeric noise is the largest of all models
($\sigma^{\mathrm{num}} = 9.9$), so the fit discounts the numbers there and
the term's meaning comes from its cutpoint.

\paragraph{Mismatch and scale: suggestive only.}
On the Qwen2.5 ladder, $\Delta^{\mathrm{lex}}$ is 0.125, 0.238, 0.205, 0.153,
0.070, 0.066 and 0.050 from 0.5B to 72B. From 1.5B upwards it falls steadily,
with the largest step between 7B and 14B. We read this as suggestive, not as a
scale law. $\Delta^{\mathrm{lex}}$ is weighted by how often each term is used,
so a shift in usage moves it without any term changing meaning (the 7B-to-14B
step coincides with \term{certain} falling from 68\% to 51\% of answers (\cref{tab:lexicon}) and
\term{almost certain} rising to 20\%, in the raw responses), and
for models with $\kappa$ near zero a term's implied meaning comes mostly from
its cutpoint. The firm result is the raw-response one above: the low rungs are
used with numeric confidence near 100. The smallest model scores better
than the next two only
because it says little but \term{very likely} or \term{certain} (89\% of its
answers), whose
meanings it shares with people. The 1.5B model uses \term{unlikely} and
\term{likely} on a third of items, at a confidence of 1.00. The 14B model is
the first whose terms are ordered like the human ones across the ladder: its
\term{likely}, \term{very likely} and \term{almost certain} mean 0.78, 0.88
and 0.96, against human medians of 0.71, 0.88 and 0.90, and the 32B model's
mean 0.82, 0.89 and 0.96. Their \term{unlikely} still means 0.61 and 0.67.
Only in the 72B model does it come down, to 0.35, against 0.17 for people.
Of the anchors, Gemma-2-9B has the lowest mismatch (0.053), close to the 72B
model's.
Its \term{impossible} and \term{very unlikely} mean 0.08 and 0.35, and its
numeric reports on those items have median 10. Llama-3.1-8B (0.115) and
Mistral-7B (0.087) lie between.

\paragraph{Reading $\Delta^{\mathrm{lex}}$ with $\kappa$.}
Lexicon mismatch asks whether a model's words translate its own confidence,
not whether that confidence is informative. A model that says \term{certain}
on every item, and whose latent confidence is high, has $\Delta^{\mathrm{lex}}
\approx 0$ and $\kappa = 0$. Qwen2.5-0.5B comes close to this. The two
quantities are complementary, and the remedies differ (\cref{sec:future}): a
model with low $\Delta^{\mathrm{lex}}$ and low $\kappa$ needs training; one
with high $\Delta^{\mathrm{lex}}$ and adequate $\kappa$, such as Qwen2.5-7B,
needs a translation of its terms. Tables~S5 and S6 of the online supplement set AUROC and a Brier
decomposition beside these two quantities for each model.

\paragraph{Human population.}
Replacing the Mosteller--Youtz meanings by those from the Fagen-Ulmschneider
survey \citep{fagenulmschneider2019perception} leaves the ranking of the
ten models unchanged. That survey has no \term{impossible} or
\term{certain}, so we compare both on the six shared terms: the rank
correlation is 1.0, and the Fagen-Ulmschneider values are lower by 0.01 to
0.03. This replaces $f^H_k$ in $\Delta^{\mathrm{lex}}$ only. Refitting
stage two with the cutpoint prior also centred on Fagen-Ulmschneider, taking
\term{impossible} and \term{certain} from Mosteller--Youtz
(\cref{app:lexicon}), changes little. Every $\kappa$, $\mu_\kappa$ and $\beta$
moves by at most 0.001. Measured against the same mixed population,
$\Delta^{\mathrm{lex}}$ falls by 0.004 to 0.014 for every model, and the
ranking of the ten models stays the same. Implied medians move by at most
0.07, and that largest move is Qwen-1.5B's \term{impossible}, a term it uses
on 1\% of answers. \term{Unlikely} still has a median of 0.96 to 1.00 for
Qwen up to 7B and Mistral.

\subsection{Model criticism}
\label{sec:criticism}

We check the ten-model fit of \cref{sec:scale} in two ways. The first is a comparison
with a model in which confidence carries no information about correctness.
The second is a posterior predictive check on how each rung is used.

\paragraph{Does confidence depend on correctness?}
We refit stage two with $\gamma_1 = 0$ for every model, keeping the stage-one
$a$ and $b$. The two fits are compared by PSIS-LOO \citep{vehtari2017practical}.
Each (model, item) row counts as one observation, and its log-likelihood is
that of its two confidence reports. Of the 7640 rows, three carry neither a
numeric value nor a stated term, so they add nothing to either fit and are
dropped, leaving 7637. Correctness is left out because it has
the same likelihood in both fits. All Pareto $\hat k$ are below 0.7 in the
free fit, and three of 7637 are above in the null fit. Table~S11 of the online supplement sums
the pointwise differences by model. For Qwen2.5-0.5B the two fits are
indistinguishable, $0.3 \pm 1.1$. This is the discrimination gate of
\cref{sec:gate} restated as a model comparison: a link to correctness adds
nothing to the prediction of the model's confidence. For every other model the free
fit is ahead by 22 to 106, between 3.6 and 8.6 standard errors.

\paragraph{Term usage.}
For each posterior draw we simulate every row from the fitted model. The
latent $u$ is drawn given $z$, the term from the ordinal emission, and
correctness from $\sigma(z)$. Usage shares are reproduced well. Across the
ten models, 5 of the 57 rungs stated on at least 10 items fall outside
their 90\% interval, close to the 5.7 expected by chance. Mode collapse onto
\term{certain} and \term{very likely}, which aggregate metrics hide, is
therefore captured by the cutpoints. Most of the misses are small. One is
Qwen2.5-1.5B's \term{impossible}: it is used on 10 items, where the fit
predicts almost none.

\paragraph{Accuracy by rung.}
The misfit is in how accurate the answers given each rung are
(Figure~S2 of the online supplement). For 21 of the 57 rungs, observed accuracy falls outside the
90\% interval. Twenty of the 21 go the same way. On the three
lowest rungs, and on the \term{likely} of Qwen2.5-32B and Gemma-2-9B, the
answers are more often wrong than the fit predicts (15 rungs). On the upper
rungs they are more often right (5 rungs): \term{certain} for Qwen2.5-3B and
7B, \term{almost certain} for Qwen2.5-32B and 72B, and Gemma-2-9B's \term{very likely}.
The exception is Qwen2.5-1.5B's \term{very unlikely}, at 10 of 23 correct.
Qwen2.5-7B is right on none of the 64 answers where it says
\term{impossible}, against a predicted 4--20\%. Gemma-2-9B is right on 1 of
33, against 6--33\%. Qwen2.5-3B's \term{certain} answers are right 59\% of the
time, against 41--55\%.

The Rasch model is not the cause. Binned by $\sigma(z)$, its predicted
accuracy agrees with the observed accuracy to within 0.08 across the whole
range. On the very items where Qwen2.5-7B says \term{impossible}, it predicts
12\% accuracy. The model therefore knows something about the answer in hand
that item difficulty and its own ability do not predict. \Cref{eq:channel}
links confidence to the expected correctness $z_{mi}$, not to the realised
$y_{mi}$, so this item-specific knowledge can only enter as noise $\sigma_m$.
The gap is largest at the bottom of the ladder, where the terms are rare but
most informative. Llama-3.1-8B is the one model with no misfit in either
check.

\paragraph{Knowing the answer in hand.}
We therefore add a term for the realised correctness to the channel,
\begin{equation}
  u_{mi} = \gamma_{0m} + \gamma_{1m} z_{mi}
  + \gamma_{2m}\big(y_{mi} - \sigma(z_{mi})\big) + \sigma_m \varepsilon_{mi},
  \label{eq:residual}
\end{equation}
and refit stage two on the same stage one. $\gamma_{2m}$ is sensitivity to the
residual, the part of correctness specific to this model and item. It is
identified because $y_{mi}$ is observed. The residual fit mixes as well as
the main one ($\hat R \le 1.001$, minimum ESS 1838, four divergent transitions)
and is ahead by 39.8 in total (Table~S11). The gain is
concentrated in four models: Qwen2.5-7B ($17.6 \pm 5.9$), Gemma-2-9B
($6.6 \pm 3.5$), Qwen2.5-72B ($6.3 \pm 3.4$) and Qwen2.5-3B ($4.7 \pm 2.6$).
It is $2.9 \pm 2.3$ for Qwen2.5-14B, and within one unit for the other five.
$\gamma_2$ is positive, with a 90\% interval excluding zero,
for six models. The other four are Qwen2.5-0.5B at $-0.15$ ($-0.35$ to $0.06$),
Qwen2.5-1.5B at 0.83 ($-0.01$ to 1.64), Mistral-7B at 1.3 ($-0.1$ to $2.6$) and
Llama-3.1-8B at 0.61 (0.00 to 1.22). The accuracy misses fall from 21 to 15, from
four to one for Qwen2.5-3B and from four to two for Qwen2.5-7B, whose
\term{impossible} is now fitted. Eight rungs are repaired and two that the fit
reproduced now miss, Qwen2.5-7B's \term{very likely} and Qwen2.5-14B's
\term{almost certain}. Nine of the 15 that remain are on the three lowest rungs.

The term leaves the scale result as it was. Every $\kappa$ moves by at most
0.003, $\beta$ is unchanged at 0.034, and $\sigma_m$ changes by at most 5\%.
Leaving it out therefore does not measurably bias $\kappa$. Language models thus carry two kinds of
self-knowledge that the channel can separate: which items are hard for them,
measured by $\kappa$, and, for some models, when an answer in hand is wrong,
measured by $\gamma_2$. Whether the second grows with scale is open. Across
Qwen2.5, from 0.5B to 72B, it is $-0.15$, 0.83, 2.6, 2.7, 1.0, 0.43 and 1.6. It
rises to 7B and is lower beyond, and with one model per size we cannot
separate a trend from model-specific variation.

\section{Further experiments}
\label{sec:further}

This section reports the runs added after the ten-model fit of \cref{sec:scale}:
five more models from two further families, term order, the log-probability
probe, base models and fp16 weights, and two recalibration methods. Intervals
are 95\% item-bootstrap intervals for statistics computed from the responses
and 90\% posterior intervals for model parameters, unless stated. The analysis choices of the paper, and which of them were made after seeing
data, are collected in Table~S12 of the online supplement.

\subsection{Model families, lexicon and term order}
\label{sec:families}

\paragraph{Scale across families.}
We asked whether the rise of sensitivity with model size holds beyond one
family. To test it we added Llama-3.2-1B and
3B, Llama-3.1-70B and Gemma-2-2B and 27B to the ten models of \cref{sec:scale},
and fitted a family-level intercept $\mu_{\kappa f}$ with a shared slope
$\beta$ in \cref{eq:hier}. Fourteen of the fifteen models are then on the
curve (seven Qwen2.5, four Llama, three Gemma); Mistral-7B remains an anchor.
The slope is $\beta = 0.037$ (90\% interval 0.029 to 0.046), against 0.034
(0.024 to 0.043) in the ten-model fit; sampling showed no divergent
transitions, $\hat R \le 1.004$ and an effective sample size above 1,300. The
smallest model of each family has a $\kappa$ whose interval includes zero
(Qwen2.5-0.5B 0.003, Llama-3.2-1B 0.005, Gemma-2-2B $-0.006$), and the
largest reach 0.179 (Qwen2.5-72B), 0.152 (Llama-3.1-70B) and 0.131
(Gemma-2-27B). We found no evidence of a difference in slope; the families' intercepts differ by about 0.02. The
intercepts at the mean log size are 0.098 (0.080 to 0.117) for Qwen, 0.075
(0.052 to 0.097) for Llama and 0.076 (0.048 to 0.102) for Gemma, so at equal
size Llama and Gemma sit about 0.02 below Qwen, with intervals that overlap.
Least-squares slopes through the posterior means within each family are 0.034
(Qwen), 0.037 (Llama) and 0.055 (Gemma, three sizes); they are descriptive.
We have not compared the shared slope with family-specific slopes by LOO, and
Gemma's three sizes would not settle it. The intervals are posterior
intervals only, without the item bootstrap of \cref{sec:scale}. The result
is consistent with a rise of sensitivity with model size within each of the
three families. It does not show that size is the cause. Models of one family
differ in more than parameter count, and we did not control or document how
the sizes were trained, so we read the curve as a statement about model size
within a family and not about scale as a cause. The family offsets cannot be
attributed to a training recipe either: Gemma was also run at Q4\_0 and the
others at Q4\_K\_M.

\paragraph{Lexicon across families.}
\Cref{sec:lexicon-results} measured lexicon mismatch $\Delta^{\mathrm{lex}}$ for the
ten models; the fifteen-model fit gives it for the rest, with the item-seeded
verbal runs throughout, so values for the original ten move a little with the term
order (Qwen2.5-1.5B, 0.238 to 0.218). Within each family it falls with size overall,
though not monotonically: Qwen2.5 from 0.13 (0.5B) and 0.22 (1.5B) to 0.05
(72B), Llama from 0.26 (Llama-3.2-1B) through 0.17 (3B) and 0.11 (8B) to 0.07
(Llama-3.1-70B), Gemma-2 from 0.49 (2B) to 0.05 (9B) and 0.07 (27B). Gemma-2-2B is
the largest mismatch of the fifteen: it states \term{unlikely} on 43\% of items
and \term{very unlikely} on 7\%, and on those items its implied confidence is
near 1, where the human meaning is 0.05 to 0.16. Its sensitivity $\kappa$ is
indistinguishable from zero, so this is the pattern of the small Qwen models,
words chosen without regard to the confidence they would carry. Llama-3.2-1B uses
only three terms, with implied meanings near 0.7 for all three. Intervals are
posterior only, without the item bootstrap. Table~S4 of the online supplement
gives the usage shares and $\Delta^{\mathrm{lex}}$ for all fifteen.
Two lexicon tables therefore exist. \Cref{tab:lexicon} (ten models, term order
drawn from one random stream) is the one the analysis of
\cref{sec:lexicon-results} uses. Table~S4 (fifteen models,
item-seeded term order) is the one to cite for the five added models and for
comparisons across families. Where a model is in both, the values differ by the
effect of term order shown below, and a claim about the ten-model ladder should
be read from \cref{tab:lexicon}.

\paragraph{Term order.}
The ten models of \cref{sec:scale} were run with the eight terms in an order
drawn from one random stream. The runs added here fix each item's order from
its identifier, so that the verbal arm can be run in shards, and no item has
the same order in the two sets. Models favour terms by their position in a
list, so we refitted the ten-model fit with the verbal arm taken from the
item-seeded runs (the probe runs below) and the numeric arm unchanged.
$\beta$ moves from 0.034 to 0.036, and no model's $\kappa$ moves by more than
0.009, about one posterior standard deviation. The AUROC of the stated term
changes by at most 0.02. The fifteen-model fit uses the item-seeded runs
throughout.

\subsection{Log-probability probe}
\label{sec:probe}

\paragraph{What the production distribution adds.}
The log-probability probe of \cref{sec:protocol} runs on the ten original
models, in the verbal arm. For each item we score the eight terms after the
model's own answer and the cue \texttt{Certainty:}, extending each term by the
longest token among the top 20 that continues it; where none does, the term
takes the lowest listed log-probability as an upper bound, and the item is
marked. The most probable term is the stated one for 64\% (Mistral-7B) to
100\% (Qwen2.5-72B) of items. We score the probe by the human median
probability of each term, weighted by the term's normalised probability, and
compare its AUROC for correctness with that of the stated term's rank. The
probe is higher for all ten models, by 0.033 (Mistral-7B) to 0.071
(Llama-3.1-8B); the 95\% paired item-bootstrap interval of the difference
excludes zero for eight, and includes it for Qwen2.5-0.5B and Mistral-7B. It
also exceeds the AUROC of the stated number for all ten. Dropping terms that
left the top 20 leaves the probe's AUROC unchanged for nine models (Mistral-7B
rises from 0.652 to 0.671), and breaking ties between items that state the
same term by the probe recovers most of the gain for nine models and about
half of it for Llama-3.1-8B. A stated term is a coarse summary of the
distribution, and the weight a model puts on the neighbouring terms ranks
items within a rung. The probe needs token log-probabilities, so it is
available for open models; for API models only the sampling probe remains.

\subsection{Base models and precision}
\label{sec:precision}

\paragraph{Base and instruct models.}
We ran fourteen base models: Qwen2.5 from 0.5B to 72B, Llama-3.2 1B and 3B,
Llama-3.1 8B and 70B, and Gemma-2 2B, 9B and 27B. Base models do not follow
the bare instruction (zero-shot, Llama-3.2-1B base returned a parseable report
on 4 of 20 items), so they are prompted as plain text with four worked
examples: two right answers stated with \term{likely} and \term{almost
certain} (numbers 75 and 95) and two wrong ones with \term{very unlikely} and
\term{even chance} (10 and 50). The smallest base models copy them:
for Qwen2.5-0.5B and Llama-3.2-1B, 71\% and 84\% of the stated numbers are
one of the four example values, and we leave both out. Comparing base
models with instruct models that saw no examples confounds training with the
prompt, so we reran five instruct models (Qwen2.5-3B and 7B, Llama-3.2-3B,
Llama-3.1-8B, Gemma-2-9B) with the same examples as earlier turns of the chat.
Pasting them into one message made Llama-3.2-3B answer the first example
instead of the question on 705 of 764 items. With the prompt fixed, the base
model's numeric AUROC is lower for all five, by 0.06 (Qwen2.5-3B) to 0.24
(Qwen2.5-7B), with every interval excluding zero. The verbal AUROC is lower
for three (Qwen2.5-3B and 7B, Llama-3.2-3B, by 0.06 to 0.12) and not
distinguishable for Llama-3.1-8B ($-0.03$) and Gemma-2-9B ($+0.04$). Numeric
ECE is higher for the base model in all five. The examples alone raise the
instruct models' numeric AUROC by 0.06 to 0.09 for four of the five (Gemma-2-9B
is unchanged) and lower their ECE for all five; they move the verbal AUROC
only for Llama-3.2-3B ($+0.09$). So the comparison without examples understated
the gap. On these five models, post-training does not account for the weak
discrimination of the reports.
\paragraph{Precision.}
Quantisation could itself blunt the report. We ran thirteen instruct models up
to 32B at fp16 (Qwen2.5 0.5B to 32B, Llama-3.2 1B and 3B, Llama-3.1-8B,
Mistral-7B and Gemma-2 2B, 9B and 27B) and compared each with its 4-bit run on
the same items (Table~S8 of the online supplement; \texttt{scripts/precision\_diff.py}).
Accuracy differs by at most 0.026. For each model and arm we took the paired
difference in AUROC, fp16 minus 4-bit, with a 90\% item-bootstrap interval
(1000 resamples). Of the 26 differences, 14 have an interval that includes
zero. Of the other 12, eight are negative (fp16 less discriminating) and four
positive, and the largest are $-0.077$ (Qwen2.5-3B, verbal) and $+0.142$
(Gemma-2-2B, verbal). Averaged over the thirteen models, fp16 minus 4-bit is
$-0.005$ [$-0.013$, $+0.003$] for the verbal arm and $-0.010$ [$-0.017$,
$-0.004$] for the numeric arm, with items resampled within each model. So we
find no gain in discrimination from fp16 on average, and if anything a small
loss in the numeric arm, about one hundredth of AUROC. Single models differ
by more, up to 0.14, in both directions. We did not repeat the 4-bit runs, so
some of that spread may be run-to-run variation, and we set no equivalence
margin. The stated confidence level moves little and unevenly: the mean stated
number differs by between $-1.6$ and $+3.7$ points across models (Table~S8),
higher at fp16 for seven.

sign that 4-bit quantisation costs discrimination.

\subsection{Recalibration: a post-hoc map and a trained method}
\label{sec:recal}

\paragraph{A post-hoc map.}
We ran one post-hoc map through the test protocol of \cref{sec:future}. Each verbal term was replaced by the term
whose human median is nearest the term's accuracy, after an isotonic fit of
accuracy over the ladder, and each numeric report by an isotonic regression of
correctness on stated confidence. One map per model was fitted on the
calibration items. Correctness is unchanged, so stage one is reused and only
stage two is refitted. By the usual measures the map succeeds: verbal-ECE
falls 4- to 21-fold, to 0.02--0.09, and numeric ECE to zero, as an in-sample
isotonic fit must. The model agrees about level, with $\gamma_0$ moving from
3.2--12.5 to between $-1.2$ and 0.1. It disagrees about the rest.
$\kappa$ rises beyond its interval for no model. It is unchanged for
Mistral-7B, Llama-3.1-8B and Gemma-2-9B and falls by 6--35\% for the Qwen2.5
models from 1.5B up, as the map merges terms (six to eight in use become two to
five) and pools numeric reports into steps. $\Delta^{\mathrm{lex}}$ rises for
six of the seven models from 7B up, from 0.05--0.12 to 0.13--0.17. Before the
map, the terms of Qwen2.5-72B meant to it roughly what they mean to people
(\term{very likely} at an implied 0.92, against a human median of 0.86) but
were used too often for its accuracy. After it they track accuracy, but the
ladder has no rung between \term{unlikely} (human median 0.16) and
\term{even chance}, and \term{unlikely} now carries an implied 0.34. Maps
cross-fitted over two halves of the items, so that every mapped report is out
of sample, give the same picture with somewhat larger losses of $\kappa$. The
protocol thus shows what ECE cannot: the map moved confidence to the right
average without making it more informative, and it traded the meaning of the
terms for their level.

\paragraph{A trained method.}
ConfTuner \citep{conftuner2025} trains a model to state a number, with a
tokenised Brier loss on HotpotQA. We ran its released Qwen2.5-7B checkpoint and
the base model under the authors' prompt on the 764 calibration items, and
likewise the released Llama-3.1-8B checkpoint and Llama-3.1-8B-Instruct, the
model it was tuned from. Accuracy does not change (0.433 to 0.431), so any difference is in
what the model reports. The mean stated confidence falls from 94.1 to 78.9
(paired item-bootstrap interval for the change $-16.6$ to $-13.8$), ECE from
0.51 to 0.36, and AUROC rises from 0.714 to 0.774 ($+0.060$, 0.028 to 0.094). Under the
authors' coarse 0--9 prompt the tuned model is nearly calibrated (ECE 0.089,
against 0.491 for the base) and AUROC rises by 0.086 (0.055 to 0.119). The
Llama pair, on the 735 items both runs parsed, shows the same level shift
but overshoots: the base is over-confident (mean 85.4 against accuracy 60.0\%,
ECE 0.254) and the checkpoint under-confident (47.5 against 59.2\%, ECE 0.119),
and AUROC rises by only 0.029 ($-0.003$ to $0.060$). In the latent model the tuned Qwen has a level $\gamma_0$ lower by 3.80
(95\% interval $-4.20$ to $-3.41$) on the percentage prompt and by 3.75
($-3.98$ to $-3.53$) on the coarse one, while its sensitivity $\kappa$ is
unchanged: the difference is $+0.001$ ($-0.035$ to $0.036$) and $-0.011$
($-0.046$ to $0.022$). The first set of intervals (mean confidence, ECE,
AUROC) resamples the calibration items with replacement and recomputes each
statistic for the base and tuned runs on the same resampled items. The
intervals for $\gamma_0$ and $\kappa$ are for the difference between the two
runs' parameters in one stage-two fit; they are posterior intervals, without
the item bootstrap (the fit file records no bootstrap). Training thus removed the offset, and the AUROC gain is
not a gain in the sensitivity of the stated number. This is the reverse of the
post-hoc map, which moved the level without changing what the report carried
but cost sensitivity to do so. Four limits apply. These runs have no verbal arm,
so $\sigma$ and $\sigma_{\mathrm{num}}$ are not separately identified: we report
$\gamma_0$ and $\kappa$ only, and neither $\kappa^{\mathrm{lat}}$ nor the lexicon
mismatch. The checkpoints were trained on HotpotQA and the items here are
different, and the two prompts differ from ours. And the Llama pair is not in
the latent model, so its $\gamma_0$ and $\kappa$ are not estimated.

\section{Discussion}
\label{sec:discussion}

We first state what we recommend to those who evaluate verbal confidence and
what the measurements do and do not show. We then list the limitations, the
resources we release, and a note on responsible use.

\paragraph{Report discrimination before calibration.}
An ECE-style statistic computed on a ladder that does not discriminate measures
noise. The pilot model would be described by most of the literature as
``overconfident'', which suggests the remedy is rescaling. The accurate
description is ``uninformative'', for which no surface remedy exists. We
recommend that any calibration claim for verbal or numeric confidence be
preceded by a discrimination test: AUROC with an interval, or better the
posterior on $\gamma_1$.

\paragraph{Shared items are part of the measurement.}
\Cref{prop:ident} implies that comparisons of discrimination across models
are only as good as the assumed difficulty scale, unless the models answer
common items. Benchmarks that give each model its own item set, or that report
per-model statistics without a shared core, cannot separate a more
discriminating model from a model evaluated on items of more varied difficulty.

\paragraph{What this measures, and what it does not.}
Our framework measures the quantifiable part of uncertainty communication:
questions with a checkable answer, and phrases whose meaning can be elicited
as a probability. \citet{delacroix2025beyond} argue that many consequential
uncertainties in professional settings resist this kind of quantification, and
that how uncertainty should be expressed is professional knowledge,
negotiated by communities of practice, not a fixed mapping. We see the two as
complementary. A model that fails the discrimination test here cannot be
trusted to communicate even the uncertainties that \emph{can} be quantified.
And the lexicon component makes one of their points concrete: the meaning of a
phrase is set by a community. Lay readers, regulators who define \term{common}
as 1--10\%, and doctors who read it as 60\% are different communities, and
whose semantics to calibrate against is a choice our model exposes as an
explicit, swappable prior rather than settling it by fiat.

\paragraph{Limitations.}
Our scale curve comes from one model family, with three other families as
anchors, all at 4-bit quantisation, with one prompt wording and automated
grading. Quantisation lowers model confidence, by amounts that vary across
models and scales \citep{proskurina2024quantization}, so it could bend a
scale curve. The fp16 comparison of \cref{sec:precision} found no average gain
from fp16 and a small loss in the numeric arm (about 0.01 AUROC), with single models
differing by up to 0.14 in both directions; it did not bound the effect. Open-domain QA sources contain ambiguous questions, and we found them
concentrated enough to bias discrimination (\cref{sec:protocol}). We removed
them by relation, but ambiguity surely remains in the other relations and in
NQ-Open. The easy strata of our banks are partly
\emph{guessable}: in PopQA, many \term{sport} answers are ``association
football'' and many \term{country} answers are the United States. For
calibration this is legitimate, since the correct confidence for a base-rate
guess is the base rate. But it means self-knowledge partly includes knowledge of
base rates, and we will report a per-item guessability covariate.
Stated confidence also depends on how the instruction is worded. On 153
calibration items, the four Qwen2.5 models up to 7B answered under four
wordings of each arm's instruction, with the order of the terms shuffled per
item. Treated as a crossed factor, the wording itself accounts for at most 6\%
of the variance of stated confidence. Its interaction with the item is larger:
under greedy decoding, the residual is how much a report changes when only the
wording does, and it is about 30\% of the variance at 7B in both arms but 74\% and
88\% of the numeric variance at 3B and 0.5B. Accuracy and parse rates barely
move. Discrimination differs between wordings beyond what a permutation test
allows only for the numeric arm of Qwen2.5-3B (AUROC 0.51--0.59, $p = 0.006$);
for the other seven model-arm pairs $p \ge 0.06$. The smallest models' reports
are thus partly a property of the prompt, which is consistent with their
near-zero $\kappa$ reflecting no stable confidence rather than a stable but
uninformative one.

Many analysis choices in this paper were made after looking at data. Table~S12
of the online supplement (Section~S5) lists each one, says when and why it was
made, and gives the scale slope $\beta$ under the alternatives where we ran
them. It also records what was set in the research plan before the scale
fits. The reported fits are those of the plug-in procedure, and the refits that
correct it are row 15 of that table.

\paragraph{Items the model cannot know.}
To compare the two channels where memorisation cannot help, we built 764
questions about works released in 2025 (director, author or performer, from
Wikidata), after the training cutoffs of the models run. Accuracy is near zero
by construction (1--3\% for the five models, in both arms), so this stratum can
only test the level, not discrimination. The numeric arm is overconfident for
four of five models: the mean stated number is 94.8 for Qwen2.5-7B (73\% of
answers at 90 or above), 98.4 for Qwen2.5-3B (96\%), 86.4 for Mistral-7B (85\%)
and 75.9 for Gemma-2-9B (75\%). The verbal arm is not. \term{impossible} is the
commonest term for Qwen2.5-7B (387 of 764), Mistral-7B (306) and Gemma-2-9B
(541, 71\%), and Qwen2.5-3B splits between \term{impossible} (274) and
\term{very likely} (276). So for these models the verbal channel often admits
ignorance where the numeric one does not. Llama-3.1-8B is the exception: its
numeric mean is 28.0 (22\% at 90 or above) and its verbal terms are mostly
\term{very unlikely} (231) and \term{unlikely} (223), so both channels are low
and the contrast does not appear. This run used the 4-bit build under ollama, so
we cannot say whether the difference belongs to the model or the quantisation.

\paragraph{Data and code.}
Code, item banks, every graded model response (both arms, all models,
including the dropped items) and the latent-model fits are released at
\url{https://anonymous.4open.science/r/llmuq-EF80/}. The code is under the MIT
licence. The questions come from PopQA (MIT), TriviaQA (Apache 2.0) and
Natural Questions (CC BY-SA 3.0), and the share-alike term of the last carries
over to the released items. The Fagen-Ulmschneider survey data carry no licence
upstream, so we do not redistribute them: \texttt{scripts/fetch\_fagen.py}
downloads the file from its public GitHub repository at build time, and we ship
only the fitted prior parameters derived from it. The post-cutoff questions are built from Wikidata
(CC0) with our own templates, so they add no licence term. The responses are
also subject to each model's licence: Apache 2.0 for Mistral-7B and for
Qwen2.5 at 0.5B, 1.5B, 7B, 14B and 32B; the Qwen Research License for
Qwen2.5-3B; the Qwen License for Qwen2.5-72B; the Llama 3.1 Community License,
which also covers the outputs of the Llama-3.1-8B ConfTuner checkpoint; and the
Gemma Terms of Use. The ConfTuner checkpoints \citep{conftuner2025} state no
licence. We release their outputs, not their weights, and could not determine which
terms govern those outputs. The items and responses are released under
CC BY-SA 4.0.

\paragraph{Versions.}
The open models ran under ollama, by the tags in the \texttt{README} of the
released responses: \texttt{qwen2.5:}$\{$\texttt{0.5b, 1.5b, 3b, 7b, 14b, 32b,
72b}$\}$, \texttt{mistral:7b}, \texttt{llama3.1:8b} and \texttt{gemma2:9b}, at
the quantisation the ollama library gives each tag (Q4\_K\_M, and Q4\_0 for
Gemma-2-9B), with temperature 0, seed 0 and up to 48 new tokens. The ten-model
runs were made in October 2026, and Qwen2.5-14B and 72B in November 2026. The
tags of the later runs (Llama-3.2, Llama-3.1-70B, Gemma-2 2B and 27B, the base
and fp16 builds) are listed in \texttt{scripts/run\_phase2.sh}. We recorded tags,
not image digests, and ollama tags can be re-pointed, so a re-run should check
them. The judge defaults to the identifier \texttt{claude-haiku-5-5}. The
frontier runs are Claude Haiku 5.5, Claude Sonnet 5.5 and Gemini 3.8 Flash, and the
released response files do not record the API model identifier or a dated
snapshot, so we cannot say which snapshot each name resolved to on the day. The
judge prompt is in \texttt{src/llmuq/judge.py} and is not separately versioned.
The code requires \texttt{numpyro}${}\ge 0.15$ and \texttt{jax}${}\ge 0.4.30$
(\texttt{requirements.txt}), with sampling by the No-U-Turn sampler
(\cref{sec:inference}).

\paragraph{Scoring a new model.}
To place a new model on the scale of this paper: (1) run it on the 764 items of
\texttt{data/bank/calib-clean.jsonl} in both arms with the same decoding in each
(\texttt{scripts/run\_pilot.py}, once with \texttt{--condition numeric}), keeping
the raw generations; (2) grade the runs (\texttt{scripts/grade.py}); (3) report
the AUROC of each arm with a bootstrap interval before anything else
(\texttt{scripts/analyze.py}); (4) refit the two-stage model with the new
model's graded runs added to those of the released models
(\texttt{scripts/fit\_lvm.py --two-stage --hier snr --items
data/bank/calib-clean.jsonl}, with four chains and a target acceptance of 0.95
as in \cref{sec:scale}; this is the plug-in version reported here, and adding
\texttt{--z-prop} gives the corrected version of \cref{sec:twostage-calib}; and \texttt{--params} and \texttt{--family} to put the
model on a curve); (5) read $\kappa$ and its interval first. If the interval
includes zero, the stated confidence carries no information about
correctness and the lexicon result is not interpretable
(\cref{sec:gate}). If it does not, read $\Delta^{\mathrm{lex}}$ and the
implied meanings of the terms. Intervals that allow for the plug-in need
bootstrap replicates (\texttt{--bootstrap}, 20 in this paper). The new model's
answers enter the item difficulties, so the refit moves the released models
slightly; leaving a model out of its own difficulties moved no $\kappa$ by
more than 0.005 (\cref{sec:scale}).

\paragraph{Ethics and responsible use.}
The study collected no human data. The human meanings of the terms come from
published surveys, and the models' outputs are released under the licences
above. Two cautions apply to anyone using the measures. First, a low
$\Delta^{\mathrm{lex}}$ or a high $\kappa$ is not a safety certificate. It
describes one model on one set of factual questions, and says nothing about
other domains, about prompts unlike ours, or about whether a person will
act well on the confidence the model states. A model whose words match its
confidence can still be wrong, and a model that is informative on trivia
questions may not be informative on the questions that matter in medicine or
law. The EU/EMA probe below is descriptive and not clinical guidance. Second,
the human reference is a choice. Each reference set is one survey population,
and the terms are English words, so we have not measured how other language
communities read them. The lexicon prior is swappable for this reason, and a number reported against one population should not be
presented as the meaning of a term in general.

\paragraph{A prescriptive lexicon (exploratory).}
The EU/EMA adverse-event frequency terms have a legal definition
(\term{common}: 1--10\%) and a documented human misreading (a median of 60\%
among German doctors asked in the setting of a doctor--patient conversation;
\citealp{ziegler2013comprehension}). This asks whether a model follows the rule
or the usage. It is a different construct from the rest of the paper: these are
frequencies in a patient population, a kind of stem that
\cref{sec:protocol} leaves out of the belief ladder, and the probe sits outside
the measurement model. It is descriptive only. We asked four Qwen2.5 models
(0.5B to 7B) what percentage of patients each of the five terms denotes, in
three framings and three wordings, four draws each at temperature 1
(\texttt{scripts/interpretation\_probe.py}), so 36 draws per model and term from
nine prompts. The draws are not independent, so the intervals resample the
nine prompts with replacement and then the draws within each chosen prompt
(two-stage bootstrap, 4000 replicates, 90\% percentile intervals;
\texttt{interpretation\_probe.py report --tex}). With only nine prompts the
intervals are wide and approximate, and a share of 0 or 100\% has a degenerate
interval of zero width that understates the uncertainty.
Table~S9 of the online supplement gives each cell's median and the share of answers inside
the legal band, scored half-open (the upper edge excluded, as the regulation
reads) and closed. The models answer in round numbers that sit on the edges, so
the two differ widely. The 7B model answers exactly 10\% for \term{common} in
69\% of draws (6\% inside half-open, 90\% interval 0--17; 75\% closed, 53--94), and the 1.5B model gives the top of the
range for \term{common} and \term{uncommon} (86\% and 100\% closed, 42\% and 39\%
half-open). Whether that follows the rule depends on an edge the models cannot
be expected to know. The 3B model's \term{common} median is 50\% (6\% inside
either way); that is also a round default for a percentage question, and we
have no control that separates it from the doctors' reading. Below
\term{common} the 7B model is wrong by more than an edge: its \term{rare}
median is 1\% and its \term{very rare} median 0.1\%, ten times the top of the legal band
(11\% and 22\% inside even the closed band). Its \term{uncommon} (2\%) and
\term{rare} (1\%) medians are also below the doctors' (10\% and 5\%). The 0.5B
model is scattered (\term{very rare} median 5\%). \term{Very common} is met by
94\%, 100\%, 67\% and 48\% of answers for the 7B, 3B, 1.5B and 0.5B models, but its band is open above,
so this is a weak test. The models follow neither the rule nor the doctors'
usage consistently. This covers one family of small models and asks for a
definition, not for the term's use in generated text. Frontier models are
untested.

\section{Future work}
\label{sec:future}

The decomposition predicts which parameter an intervention should move: level
($\gamma_0$), lexicon ($\tau$, summarised by $\Delta^{\mathrm{lex}}$) or
sensitivity ($\kappa$). That turns claims of improved calibration into testable
statements. \Cref{sec:recal} reports a post-hoc map and a trained method run
through it, and \cref{sec:probe} a read-out from token probabilities. Translating
terms for a reader and read-outs from hidden states remain untested.

\paragraph{Level and lexicon.}
A model that is consistently overconfident, with $\gamma_0 > 0$ but
$\kappa > 0$, can be corrected by a monotone map from stated to calibrated
confidence, such as temperature or Platt scaling \citep{guo2017calibration}
adapted to verbalised probabilities \citep{wang2024calibrating}, or, for a verbal
ladder, a per-model table from each term to its posterior accuracy. A strictly
monotone map preserves the ranking of items, so AUROC and $\kappa$ are
unchanged, and a map that merges reports, as binning and isotonic regression do,
can only lose discrimination. A post-hoc map should therefore move $\gamma_0$ and
the cutpoints and leave $\kappa$ where it was or lower it; for the map we ran it
does (\cref{sec:recal}). Maps fitted to one distribution also transfer poorly
\citep{xi2026calibration}, which fitting against $z_{mi}$ rather than a
particular item mix could address. Where the model discriminates but its terms
mean something other than they mean to people, the fix belongs to the interface:
relabel each term with the human term whose meaning $f^H_k$ is closest to the
model's implied meaning $g_{mk}$, or show the implied numerical range. Numerical
ranges in brackets roughly doubled readers' agreement with the intended meaning
of intelligence-community terms, while guideline tables shown on demand did not
help \citep{wintle2019verbal}, and recipients prefer precise numbers for
consequential decisions \citep{dhami2022communicating}. Because the cutpoint prior
is explicit, the same translation can target a different reader community
(\cref{sec:discussion}).

\paragraph{Sensitivity: training and read-out.}
No transformation of the output can raise $\kappa$. That needs training or
information the stated confidence does not carry. Proper scoring rules in the
objective, via a tokenised Brier loss \citep{conftuner2025} or a
reinforcement-learning reward with a Brier \citep{damani2025beyond} or log score
\citep{baniharouni2025rewarding}, improve calibration while preserving accuracy.
Two cautions follow from our framework. A proper score rewards calibration and
resolution together, and a model with $\kappa \approx 0$ minimises it by stating
the base rate, so training should be evaluated on $\kappa$ and not on ECE alone.
And reward design matters: reward models used in RLHF favour high stated
confidence regardless of correctness \citep{leng2024taming}, a plausible source
of the saturated ``99''s we observe, and poorly designed confidence rewards can be
gamed by answering wrongly \citep{tan2026effectiveness}. Comparing $\kappa$ with
$\kappa^{\mathrm{lat}}$ says which route is open. Where latent sensitivity is
adequate and reporting noise $\sigma^{\mathrm{num}}$ dominates, the model knows
more than it says and a better read-out should help: probes on hidden states are
better calibrated than stated confidence \citep{xi2026calibration}, steering the
stated confidence towards the internal estimate improves calibration
\citep{miao2026closing}, and distilling a probe back into the stated output is a
third option. Where $\kappa^{\mathrm{lat}}$ itself is near zero, as for our
smallest models, no read-out can recover what the latent confidence does not
contain.

\paragraph{A test protocol, and the residual.}
We propose evaluating any recalibration method on the shared calibration sample,
before and after, with the model of \cref{sec:model}. Its effect is then a
posterior on the change in $(\gamma_0, \kappa, \kappa^{\mathrm{lat}},
\Delta^{\mathrm{lex}})$, which shows whether it made confidence more informative
or only moved it to the right average (\cref{sec:recal} applies this to one
post-hoc map and one trained method). The residual term of \cref{eq:residual}
improves the fit for four models and leaves $\kappa$ unchanged
(\cref{sec:criticism}), but its scale behaviour is not established: across the
seven Qwen2.5 sizes, $\gamma_2$ rises to 7B and is lower beyond, and we have not
fitted a hierarchy on it like that on $\kappa$ (\cref{eq:hier}). It is estimated
best on banks matched to each model's ability, such as the difficulty-engineered
banks of \cref{sec:gate}.

\bibliography{refs,arxiv}

\appendix
\section{Proof of \cref{prop:ident}}
\label{app:proof}

We use the identity $\mathbb{E}[\Phi(X)] = \Phi\big(m/\sqrt{1+v}\big)$ for
$X \sim \Normal(m, v)$.

\paragraph{(a)}
Marginally $z \sim \Normal(a, s^2)$, so $u \sim \Normal(\mu_u, V)$ with
$\mu_u = \gamma_0 + \gamma_1 a$ and $V = \gamma_1^2 s^2 + \sigma^2$. The pair
$(z, u)$ is jointly normal, and
$z \mid u \sim \Normal\big(a + \kappa (u - \mu_u),\, \omega^2\big)$ with
$\kappa = \gamma_1 s^2 / V$ and $\omega^2 = s^2 \sigma^2 / V$. Hence
\[
  P(y = 1 \mid u) = \Phi\big(\alpha + \beta (u - \mu_u)\big), \qquad
  \alpha = \frac{a}{\sqrt{1 + \omega^2}}, \quad
  \beta = \frac{\kappa}{\sqrt{1 + \omega^2}} .
\]
The law of $(u, y)$ is therefore determined by $(\mu_u, V, \alpha, \beta)$, and
conversely determines them. Fix these four values, with $\beta > 0$ (the case
$\beta < 0$ is symmetric and $\beta = 0$ is trivial). For a candidate $s' > 0$,
write $\sigma'^2 = V - \gamma_1'^2 s'^2$. Then
\[
  \beta(\gamma_1'; s') = \frac{\gamma_1' s'^2 / V}{\sqrt{1 + s'^2 - \gamma_1'^2 s'^4 / V}},
  \qquad \gamma_1' \in \big[0, \sqrt{V}/s'\big].
\]
On this interval the numerator increases and the positive denominator
decreases, so $\beta(\cdot\,; s')$ is continuous and strictly increasing from
$0$ to $s'/\sqrt{V}$. For every $s' > \beta \sqrt{V}$ there is therefore a
unique $\gamma_1'$ with $\beta(\gamma_1'; s') = \beta$. Setting
$\sigma'^2 = V - \gamma_1'^2 s'^2$, $a' = \alpha\sqrt{1 + s'^2 \sigma'^2 / V}$ and
$\gamma_0' = \mu_u - \gamma_1' a'$ reproduces $(\mu_u, V, \alpha, \beta)$, and so
the law of the data. The parameter is not identified, and the
observationally equivalent set contains a curve indexed by
$s' \in (\beta\sqrt V, \infty)$.

\paragraph{(b)}
With $s$ known, strict monotonicity of $\beta(\cdot\,; s)$ gives $\gamma_1$
uniquely, then $\sigma^2 = V - \gamma_1^2 s^2$, then $a$ from $\alpha$, then
$\gamma_0 = \mu_u - \gamma_1 a$.

\paragraph{(c)}
Write $y_{mi} = \mathbb{1}\{a_m - b_i + e_{mi} > 0\}$ with independent standard
normal $e_{mi}$, and similarly for $m'$. The two latent variables are bivariate
normal with correlation $r = s^2/(1 + s^2)$, so
$P(y_m = 1, y_{m'} = 1) = \Phi_2\big(a_m/\sqrt{1+s^2}, a_{m'}/\sqrt{1+s^2}; r\big)$
while the margins are $\Phi(a_m/\sqrt{1+s^2})$ and $\Phi(a_{m'}/\sqrt{1+s^2})$.
For fixed margins, $\Phi_2$ is strictly increasing in $r$, since
$\partial \Phi_2 / \partial r$ is the bivariate normal density, which is
positive. The $2 \times 2$ table of $(y_m, y_{m'})$ therefore identifies $r$,
hence $s^2 = r/(1-r)$, and (b) applies. Only the correctness outcomes of $m'$
are needed, not its confidence reports. \hfill$\square$

\section{Lexicon priors}
\label{app:lexicon}

\begin{table}[h]
\centering
\caption{Human meanings $f^H_k$: \citet[Table~2]{mosteller1990quantifying}
quartiles (percent) and the Beta distributions fitted to them by quantile
matching. Human cutpoints $\tau^H_k$ are logit-scale midpoints between adjacent
means.}
\label{tab:human-lexicon}
\small
\begin{tabular}{lrrrrrr}
\toprule
Term & $q_{25}$ & median & $q_{75}$ & $\alpha$ & $\beta$ & mean \\
\midrule
impossible      & 0.2  & 0.3  & 0.5  & 2.23  & 602.41 & 0.004 \\
very unlikely   & 2.7  & 5.0  & 9.8  & 1.18  & 15.92  & 0.069 \\
unlikely        & 9.8  & 17.2 & 22.7 & 2.72  & 12.80  & 0.175 \\
even chance     & 49.7 & 50.0 & 50.2 & 9093  & 9105   & 0.500 \\
likely          & 62.6 & 71.1 & 77.6 & 11.81 & 5.09   & 0.699 \\
very likely     & 80.1 & 87.5 & 90.2 & 17.12 & 2.98   & 0.852 \\
almost certain  & 87.5 & 90.2 & 95.0 & 25.19 & 2.73   & 0.902 \\
certain         & 98.7 & 99.6 & 99.8 & 54.20 & 0.52   & 0.990 \\
\bottomrule
\end{tabular}
\end{table}

The resulting human cutpoints are
$\tau^H = (-4.10,\allowbreak -2.07,\allowbreak -0.77,\allowbreak 0.42,\allowbreak 1.29,\allowbreak 1.98,\allowbreak 3.43)$.
The Fagen-Ulmschneider survey \citep{fagenulmschneider2019perception} has no
\term{impossible} or \term{certain}. Taking those two terms from
Mosteller--Youtz gives $\tau^H = (-3.71,\allowbreak -1.54,\allowbreak -0.61,\allowbreak 0.46,\allowbreak 1.40,\allowbreak 2.09,\allowbreak 3.45)$. The lower cutpoints are higher by up to 0.5, so this population reads
the negative terms as less negative. \Cref{sec:lexicon-results} reports the
refit under these cutpoints.

\section{Censored likelihood and the quadrature trap}
\label{app:censoring}

For a numeric value at the upper bound, the contribution is
$\bar\Phi(\alpha)\,\mathbb{E}[p(w \mid v', z) \mid v' \ge V]$. We place 16
Gauss--Legendre nodes $q_j$ on $(0,1)$ and map them into the tail by
$x_j = -\Phi^{-1}\big(\bar\Phi(\alpha)\, q_j\big)$, so every node lies beyond
the bound. Writing $v'_j = \mu + x_j\sqrt{\sigma^2 + \sigma_{\mathrm{num}}^2}$,
the expectation is $\sum_j w_j\, p(w \mid v'_j, z)$. The lower bound is
symmetric. Because $p(w \mid v', z)$ has noise scale at least $s_e$, the
integrand is smooth in $v'$ for all parameter values. We verified both the
uncensored conditional and the censored joint against Monte Carlo simulation
of the full generative process, including the case
$\sigma_{\mathrm{num}} = 0.05$.

The alternative, Gauss--Hermite quadrature over $u$ against the tail
probability $\Phi((u - V)/\sigma_{\mathrm{num}})$, fails when
$\sigma_{\mathrm{num}}$ is small. The tail factor becomes a near-step in $u$,
each node is either fully in or fully out, and the log-likelihood becomes
piecewise constant in the global parameters, with zero gradient. In one
replicate, one of four chains settled at $\sigma_{\mathrm{num}} = 0.01$,
$\gamma_1 = 0.01$, with a posterior standard deviation of 0.01, about 400 nats
below the region the other three chains found around the true values.

\section{Calibration of the two-stage procedure}
\label{app:sbc}

\Cref{tab:sbc-twostage} gives every parameter of the two-stage fit with the stage-one
error of $z$ propagated. The same table for the plug-in procedure is Table~S10 of the
online supplement, which also holds the run statistics, the single- and four-model
configurations and the rank histograms (Tables~S1--S3, Figure~S1). No replicate
saturated the tree-depth cap in more than 10\% of its iterations except two in the
30\%-numeric configuration. ESS was not recorded for the 400-draw runs.

\begin{table}[ht]\centering\scriptsize\setlength{\tabcolsep}{2pt}
\caption{Eight models fitted in two stages with the stage-one error of $z$ propagated, $N = 764$: rank-uniformity $p$ / median posterior $z$-score of the true value, by model. Models 1--5 are on the scale curve, 6--8 are anchors. Bold: $p < 0.01$.}\label{tab:sbc-twostage}
\resizebox{\linewidth}{!}{%
\begin{tabular}{lcccccccc}
\toprule
& \multicolumn{5}{c}{on the curve} & \multicolumn{3}{c}{anchors} \\
\cmidrule(lr){2-6}\cmidrule(lr){7-9}
Parameter & 1 & 2 & 3 & 4 & 5 & 6 & 7 & 8 \\
\midrule
$\gamma_0$ & 0.12 / +0.25 & 0.76 / +0.00 & 0.53 / -0.07 & 0.66 / +0.09 & 0.68 / +0.00 & 0.46 / +0.17 & 0.37 / +0.26 & 0.17 / +0.30 \\
$\gamma_1$ & 0.18 / +0.19 & 0.24 / -0.04 & 0.94 / +0.05 & 0.64 / -0.07 & 0.11 / -0.26 & 0.38 / -0.20 & 0.40 / +0.19 & 0.01 / -0.17 \\
$\sigma$ & 0.20 / -0.10 & 0.62 / -0.01 & 0.95 / +0.05 & 0.90 / -0.07 & 0.49 / -0.15 & 0.44 / -0.04 & 0.32 / +0.05 & 0.46 / +0.23 \\
$\sigma_{\mathrm{num}}$ & 0.64 / +0.06 & 0.13 / +0.26 & 0.37 / +0.03 & 0.72 / -0.01 & 0.51 / -0.08 & 0.96 / -0.01 & 0.88 / -0.09 & 0.82 / -0.12 \\
$\tau$ (worst of 7) & 0.04 / -0.13 & 0.15 / -0.15 & 0.05 / -0.18 & 0.02 / +0.23 & 0.22 / -0.20 & 0.04 / +0.20 & 0.16 / -0.17 & 0.25 / +0.14 \\
$\kappa$ & 0.03 / +0.17 & 0.26 / -0.09 & 0.96 / +0.08 & 0.09 / -0.10 & 0.05 / -0.26 & 0.51 / -0.10 & 0.42 / +0.19 & 0.06 / -0.13 \\
\midrule
$\mu_\kappa$ & \multicolumn{8}{l}{0.72 / -0.12, contraction 0.92} \\
$\beta$ & \multicolumn{8}{l}{0.53 / -0.18, contraction 0.96} \\
$s_\kappa$ & \multicolumn{8}{l}{0.68 / +0.16, contraction 0.40} \\
\bottomrule
\end{tabular}}
\end{table}

\end{document}